\documentclass[10pt,twocolumn,letterpaper]{article}
\usepackage[T1]{fontenc}

\usepackage[pagenumbers]{cvpr} 

\usepackage{todonotes}

\usepackage{makecell}

\newcommand{\method}{SemCurve\xspace}

\usepackage{algorithm}
\usepackage{algpseudocode}
\usepackage{wrapfig}
\floatname{algorithm}{Alg.}

\algrenewcommand\algorithmicrequire{\textbf{Input:}}
\algrenewcommand\algorithmicensure{\textbf{Output:}}
\algnewcommand{\AlgStage}[1]{\Statex \textcolor{vizsecondary}{$\triangleright$~\textit{#1}}}

\AtEndPreamble{%
  \crefname{figure}{Fig.}{Figs.}
  \Crefname{figure}{Fig.}{Figs.}
  \crefname{table}{Tab.}{Tabs.}
  \Crefname{table}{Tab.}{Tabs.}
  \crefname{section}{Sec.}{Secs.}
  \Crefname{section}{Sec.}{Secs.}
  \crefname{subsection}{Sec.}{Secs.}
  \Crefname{subsection}{Sec.}{Secs.}
  \crefname{subsubsection}{Sec.}{Secs.}
  \Crefname{subsubsection}{Sec.}{Secs.}
  \crefname{equation}{Eq.}{Eqs.}
  \Crefname{equation}{Eq.}{Eqs.}
  \crefname{algorithm}{Alg.}{Algs.}
  \Crefname{algorithm}{Alg.}{Algs.}
  \crefname{appendix}{App.}{Apps.}
  \Crefname{appendix}{App.}{Apps.}
}

\usepackage{pgfplots}
\pgfplotsset{compat=1.18}
\usetikzlibrary{arrows.meta}

\definecolor{vizseries1}{HTML}{2A78D6}
\definecolor{vizseries2}{HTML}{EB6834}
\definecolor{vizseries3}{HTML}{1BAF7A}
\definecolor{vizprimary}{HTML}{0B0B0B}
\definecolor{vizsecondary}{HTML}{52514E}
\definecolor{vizmuted}{HTML}{898781}
\definecolor{vizgrid}{HTML}{E1E0D9}
\definecolor{vizaxis}{HTML}{C3C2B7}

\usepackage{colortbl}
\usepackage{multirow}
\definecolor{tabours}{rgb}{0.90,0.95,0.99}
\definecolor{tabmodel}{HTML}{EBEDF0}
\definecolor{closedsourcecolor}{HTML}{4C5665}
\definecolor{openweightcolor}{HTML}{3C735B}
\definecolor{HdrQuality}{HTML}{35840D}
\definecolor{HdrEfficiency}{HTML}{ECA138}
\definecolor{HdrOverall}{HTML}{7064A8}
\definecolor{OpenWeightBg}{HTML}{F1F6F3}
\definecolor{ClosedSourceBg}{HTML}{F8F4EC}
\newcommand{\modelgroup}[2]{\textcolor{#1}{\textbf{\textit{#2}}}}
\newcommand{\bestscore}[1]{\textbf{#1}}
\newcommand{\secondscore}[1]{\underline{#1}}
\definecolor{tabgain}{HTML}{1E9A3C}

\usepackage{pifont}

\definecolor{tabboost}{HTML}{0F6B2A}
\definecolor{tabdrop}{HTML}{E60012}
\newlength{\boostpad}
\newcommand{\deltasup}[3]{%
  \settowidth{\boostpad}{\textsuperscript{$#3$}}%
  \addtolength{\boostpad}{-\tabcolsep}\addtolength{\boostpad}{1pt}%
  \ifdim\boostpad<0pt \setlength{\boostpad}{0pt}\fi
  \hspace*{\boostpad}#2\rlap{\textsuperscript{\textcolor{#1}{$#3$}}}\hspace*{\boostpad}}
\newcommand{\boost}[2]{\deltasup{tabboost}{#1}{#2}}
\newcommand{\drop}[2]{\deltasup{tabdrop}{#1}{#2}}

\definecolor{absqual}{HTML}{7A3FB8}
\newcommand{\hlqual}[1]{\textcolor{absqual}{#1}}
\newcommand{\hlspeed}[1]{\textcolor{tabgain}{#1}}
\newcolumntype{C}[1]{>{\centering\arraybackslash}p{#1}}

\newcommand{\suppmat}{Supp.~Mat.}

\usepackage{titletoc}
\def\cvprsect#1{\cvprsection[{#1}]{\texorpdfstring{\hskip -1em.~}{}#1}}
\def\cvprsubsect#1{\cvprsubsection[{#1}]{\texorpdfstring{\hskip -1em.~}{}#1}}
\def\cvprsubsubsect#1{\cvprsubsubsection[{#1}]{\texorpdfstring{\hskip -1em.~}{}#1}}

\definecolor{cvprblue}{rgb}{0.21,0.49,0.74}
\usepackage[pagebackref,breaklinks,colorlinks,allcolors=cvprblue]{hyperref}

\def\confName{CVPR}
\def\confYear{2027}

\title{Semantic Token Ordering for Faithful Video Diffusion Acceleration}

\author{Qinfeng Xiao$^{1}$ \quad Chenhan Jiang$^{2}$ \quad Hui Liu$^{3}$ \quad Bo Yang$^1$ \\ Kit-lun Yick$^{1}$ \quad Fabio Poiesi$^{4}$ \quad Guofeng Mei$^{4}$\footnotemark[2]\\
$^1$Hong Kong Polytechnic University, HK SAR \\ $^2$Hong Kong University of Science and Technology, HK SAR \\ $^3$Huazhong University of Science and Technology, China \\ $^4$Fondazione Bruno Kessler, Italy\\
{\tt\small qin-feng.xiao@connect.polyu.hk, gfmeiwhu@gmail.com}
}

\begin{document}
\twocolumn[{%
\renewcommand\twocolumn[1][]{#1}%
\maketitle
\begin{center}
  \centering
  \captionsetup{type=figure}
  \includegraphics[width=0.998\textwidth]{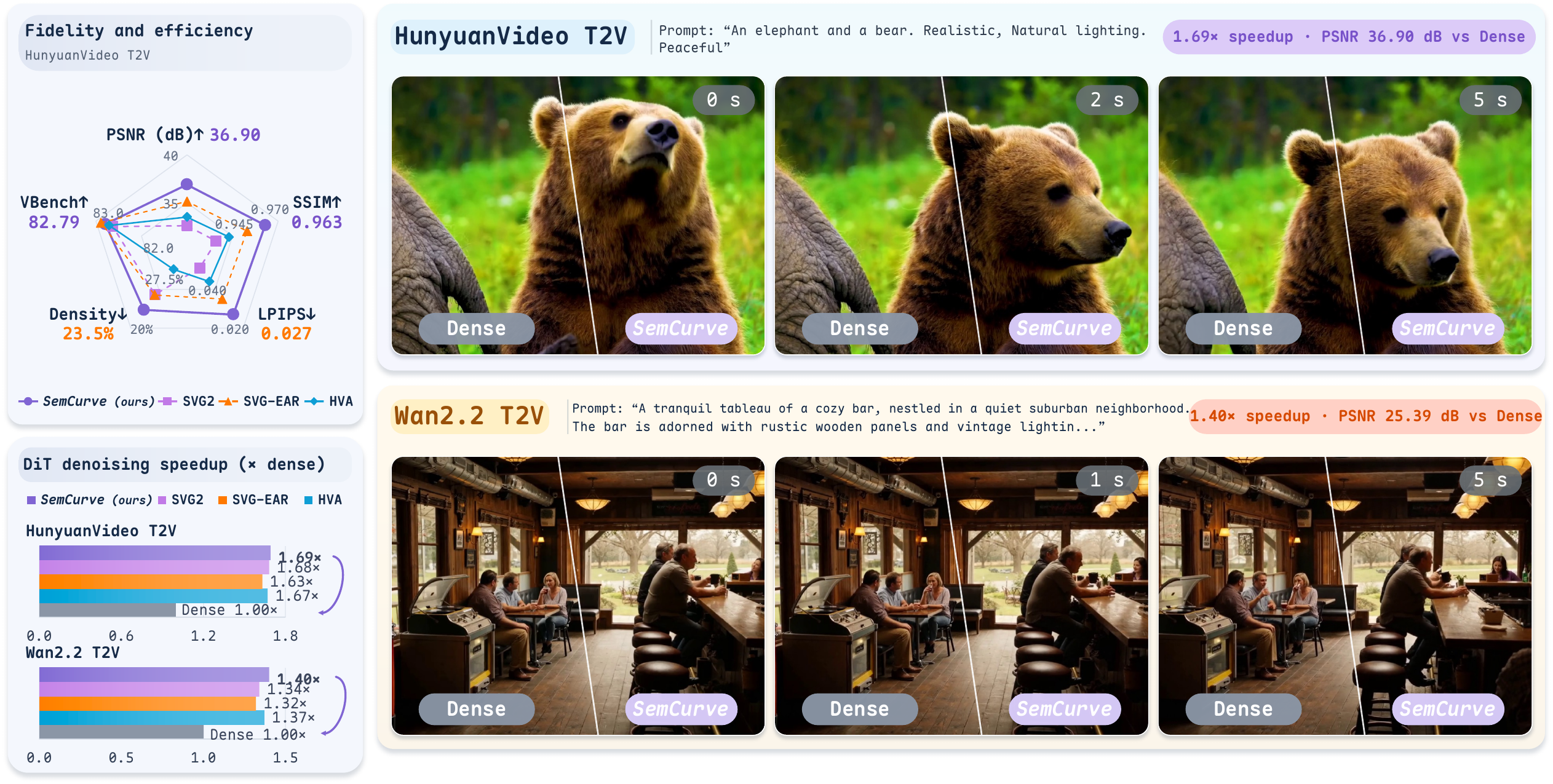}
  \captionof{figure}{Our proposed \method{} for 720p text-to-video generation.
\emph{Left:} comparisons with SVG2, SVG-EAR, and HVA, showing fidelity to dense outputs, attention density, and VBench on HunyuanVideo, alongside denoising speedup on both models. Radar axes are independently scaled; outward indicates better performance.
\emph{Right:} split-frame comparisons of dense attention (left) and \method{} (right) with matched prompts, seeds, and timestamps. Nearly continuous fur textures and window frames across the splits indicate dense-output fidelity. PSNR and speedups are test-set averages.}
  \label{fig:teaser}
\end{center}%
}]
\iftoggle{cvprfinal}{
\footnotetext[2]{Corresponding author}
}{}
\begin{abstract}
Training-free sparse attention accelerates video diffusion, but position-based blocks ignore visual content, while feature clusters either fit GPU tiles poorly or split coherent regions.
We introduce \method, which decouples semantic grouping from execution by ordering post-RoPE queries and keys along 1D \emph{semantic curves}.
Minimum-spanning-tree traversal and within-cluster seriation keep fixed-size blocks and pages coherent across cluster boundaries for unmodified paged attention kernels.
A key-variance correction improves skipped-page compensation, and error-aware routing reserves budget for poorly compensated pages.
Under classifier-free guidance (CFG), our coherent routing strategy shares pass-averaged semantic curves and unites per-pass page selections. This mitigates error amplification without dropping pass-specific pages.
On 720p HunyuanVideo and Wan2.2, \method improves PSNR against the dense video by \hlqual{0.48--1.76\,dB} over the strongest baseline, at equal or higher speed than clustering baselines, and reaches \hlqual{36.90\,dB} at a \hlspeed{$1.69\times$} speedup on HunyuanVideo.
\end{abstract}

\section{Introduction}

Video diffusion transformers~\cite{peebles2023scalable} synthesise high-quality clips, but attention dominates their cost.
At 720p resolution, self-attention takes roughly $68$--$83\%$ of the denoising time in our profiling of recent models~\cite{kong2024hunyuanvideo}.
Training-free sparse attention reduces this overhead without retraining by evaluating only a subset of token interactions \cite{xi2025svg,zhang2025spargeattn,yang2025svg2}.
Users explore prompts and seeds with a fast model, and the final video must match what a dense model would produce.
We thus target \emph{faithful acceleration}: the sparse output closely reproduces the dense one for the same prompt, input image, and seed.
This matters because typical perceptual metrics, such as VBench~\cite{huang2024vbench}, score each clip in isolation and remain insensitive to drift in objects, actions, or motion.

Existing training-free methods face a trade-off between semantic coherence and hardware efficiency (\cref{tab:relation}).
Position-based methods group tokens into fixed blocks by their spatial and temporal coordinates~\cite{zhang2025jenga,hu2026dfsattn,zhang2025spargeattn}.
These blocks map onto GPU hardware, but can mix foreground and background across object boundaries.
Feature-based methods cluster tokens by their queries and keys~\cite{yang2025svg2,zhou2026svg,lee2026hypervattention}, which captures semantic structure closely. Yet clusters vary in size and do not fit GPU tiles.
Forcing tile-sized partitions during clustering~\cite{nordenram2026clusterattention,chen2026mc} restores regularity, but it splits coherent regions and merges unrelated ones.
We observe that cluster boundaries need not be computation boundaries.
Clusters determine the order of tokens, while fixed-size blocks determine how hardware executes them.
Cluster boundaries then fall inside blocks: up to $55$--$87\%$ of blocks can straddle one, so they must remain coherent.

To address such challenges, we introduce \method, which arranges post-RoPE queries and keys along separate \emph{semantic curves} for each attention head.
A depth-first traversal of the minimum spanning tree over cluster centroids places similar clusters adjacently, while seriation within each cluster aligns its tokens with neighbouring ones.
The curves are sliced into fixed-size query blocks and key pages, and the reordered keys and values are treated as a paged KV cache, so that blocks crossing cluster boundaries stay coherent.
As tokens keep their embeddings through the permutation, dense-attention equivalence is preserved.
An unmodified paged attention kernel executes the selected pages at $1.01$--$1.02\times$ the dense kernel cost per unit of density, the fraction of interactions evaluated exactly, with no boundary padding or host--device synchronisation.
In our ablation studies, this ordering improves PSNR by $3.84$\,dB over random concatenation and $7.14$\,dB over raster order.

Coherent fixed-size pages also improve how skipped interactions and classifier-free guidance are handled.
Existing methods either discard skipped interactions or approximate them by a centroid, which underestimates a page's contribution whenever its keys vary.
\method adds a closed-form key-variance correction that accounts for this spread, improving PSNR by $1.59$\,dB over mean-only compensation.
It also adapts error-aware routing to equal-size pages, reserving budget for poorly compensated pages, gaining $1.80$\,dB over top-$p$ selection at matched density.

Classifier-free guidance (CFG)~\cite{ho2022classifier} runs two passes whose errors interact, and this interaction changes what counts as a good sparse approximation.
Routing each pass independently achieves the lowest single-pass error, yet it decorrelates the errors of the two passes, which guidance then amplifies.
Reusing the conditional layout for both passes, as in HVA~\cite{lee2026hypervattention}, falls short where the passes diverge.
Our \emph{CFG-coherent routing} builds curves from pass-averaged queries and keys, unites the page selections of both passes, and retains per-pass statistics.
It runs faster than independent routing and gains $0.86$--$2.30$\,dB in PSNR over these alternatives.

We tune hyperparameters on HunyuanVideo development prompts and transfer them unchanged to Wan2.2.
Across text-to-video and image-to-video generation at 720p, \method achieves the highest mean PSNR and SSIM against the dense video in all three settings, improving PSNR by $0.48$--$1.76$\,dB over the strongest baseline (\cref{fig:teaser}).
On HunyuanVideo it reaches $36.90$\,dB at a $1.69\times$ denoising speedup including all overheads, at equal or higher speed than clustering baselines.
On Wan2.2, gains rely on CFG-coherent routing.
SpargeAttn is faster at $1.76$--$2.15\times$, but trails by $3.2$--$8.7$\,dB in PSNR, which illustrates the cost of prioritising regularity over semantic fidelity.

\noindent In summary, our contributions are:.
\begin{itemize}
  \item We introduce \emph{semantic curves}, a token ordering that decouples semantic grouping from fixed-size execution, so that unmodified paged attention kernels run on coherent blocks and pages.
  \item We extend centroid compensation with key-variance correction and adapt error-aware routing to equal-size pages.
  \item We show that single-pass accuracy does not predict CFG fidelity, and propose \emph{CFG-coherent routing}, which shares curves and unites page selections across passes.
\end{itemize}
\section{Related Work}\label{sec:related}

\begin{table}[t]
  \centering
  \captionsetup{singlelinecheck=false}
  \caption{\textbf{Comparison of video attention methods.}
    \emph{Layout}: token ordering before blocking;
    \emph{Exact unit}: granularity of exact attention;
    \emph{Compensation}: approximation for skipped interactions.
    $^\dagger$Hilbert curve in the paper, but raster ordering
    in the released implementation used for our experiments.}
  \label{tab:relation}
  \begingroup
  \footnotesize
  \setlength{\tabcolsep}{3pt}
  \renewcommand{\arraystretch}{1.12}
  \resizebox{\columnwidth}{!}{%
    \begin{tabular}{@{}lccc@{}}
      \toprule
      \textbf{Method}
      & \textcolor{HdrOverall}{\textbf{Layout}}
      & \textcolor{HdrQuality}{\textbf{Exact unit}}
      & \textcolor{HdrEfficiency}{\textbf{Compensation}} \\
      \midrule

      \rowcolor{ClosedSourceBg}
      \multicolumn{4}{@{}l}{
        \modelgroup{closedsourcecolor}{Position-based}
      } \\
      SpargeAttn~\cite{zhang2025spargeattn}
        & 3D curve$^\dagger$ & Fixed block & None \\
      Jenga~\cite{zhang2025jenga}
        & 3D curve & Fixed block & None \\
      DFSAttn~\cite{hu2026dfsattn}
        & 3D curve & Fixed block & None \\

      \addlinespace[2pt]
      \rowcolor{OpenWeightBg}
      \multicolumn{4}{@{}l}{
        \modelgroup{openweightcolor}{Cluster-based}
      } \\
      SVG2~\cite{yang2025svg2}
        & Semantic clusters & Cluster pair & None \\
      HVA~\cite{lee2026hypervattention}
        & Merged clusters & Cluster pair & None \\
      SVG-EAR~\cite{zhou2026svg}
        & Semantic clusters & Cluster pair & Centroids \\
      ClusterAttention~\cite{nordenram2026clusterattention}
        & Split clusters & Fixed tile & Centroids \\
      MC-Sparse~\cite{chen2026mc}
        & Tile-sized queries
        & Token-level keys
        & Cached residual \\

      \midrule
      \textbf{\method{} (ours)}
        & \makecell[c]{
            \bestscore{Semantic curve}\\
            \bestscore{+ clusters}
          }
        & \bestscore{Fixed page}
        & \makecell[c]{
            \bestscore{Mean}\\
            \bestscore{+ variance}
          } \\
      \bottomrule
    \end{tabular}%
  }
  \endgroup
  \vspace{-3mm}
\end{table}

\noindent\textbf{Sparse attention for video diffusion.}
Several training-free methods exploit spatiotemporal or energy-decay patterns, as in Sparse VideoGen~\cite{xi2025svg}, Sliding Tile Attention~\cite{zhang2025fast}, and Radial Attention~\cite{li2025radial}, while XAttention~\cite{xu2025xattention} scores blocks along their antidiagonals.
SpargeAttn~\cite{zhang2025spargeattn} and PAROAttention~\cite{zhao2025paroattention} reorder tokens and combine online block filtering with low-precision kernels.
Jenga~\cite{zhang2025jenga} and DFSAttn~\cite{hu2026dfsattn} slice fixed blocks along 3D space-filling curves, using position alone.
Feature-based methods instead group tokens by their queries and keys.
SVG2~\cite{yang2025svg2} executes pairs of variable-size $k$-means clusters.
HyperVAttention (HVA)~\cite{lee2026hypervattention} clusters local windows and merges groups to improve tile utilisation.
ClusterAttention~\cite{nordenram2026clusterattention} recursively splits features into fixed-size groups, and MC-Sparse~\cite{chen2026mc} pairs tile-sized query groups with token-level key selection.
All of these methods execute the feature groups themselves, whereas \method{} uses clusters only to order tokens.

\noindent\textbf{Token ordering and paged execution.}
Reformer~\cite{kitaev2020reformer}, SMYRF~\cite{daras2020smyrf}, and HyperAttention~\cite{han2024hyperattention} build fixed blocks via hashing or random projections, and Routing Transformer~\cite{roy2021efficient} trains $k$-means routing online.
\method orders the clusters of the current step and aligns their boundaries without training.
Paged\-Attention~\cite{kwon2023efficient} pages the KV caches of LLMs, FlashInfer~\cite{ye2025flashinfer} supports planned sparse layouts, and FlashAttention-3~\cite{shah2024flashattention} provides the paged-KV interface we use.
Causal LLM methods select KV pages by key extrema, as in Quest~\cite{tang2024quest}, or by pooled keys, as in MoBA~\cite{lu2025moba} and NSA~\cite{yuan2025native}.
\method{} instead reorders both queries and keys for bidirectional attention.

\noindent\textbf{Compensation of skipped interactions.}
Approximating skipped interactions originates with Clustered Attention~\cite{vyas2020fast}, which refines the top-$k$ keys over query-centroid attention, and Scatterbrain~\cite{chen2021scatterbrain}, which combines sparse and low-rank attention.
In video diffusion, MC-Sparse~\cite{chen2026mc} reuses anchor-step residuals.
SVG-EAR~\cite{zhou2026svg} compensates skipped cluster pairs with current-step KV centroids and routes exact attention by error per cost.
ClusterAttention~\cite{nordenram2026clusterattention} also uses centroids, and discusses variance corrections without evaluating them.
\method{} extends SVG-EAR: it adds a per-query key-variance correction to fixed-page summaries.
Under CFG, HVA~\cite{lee2026hypervattention} reuses the conditional clusters and attention maps for both passes.
Our CFG-coherent routing instead shares pass-averaged curves and unites the page selections of both passes.

\section{Preliminaries and motivation}
\label{sec:prelim}

\begin{figure*}[t]
  \centering
  \includegraphics[width=\textwidth]{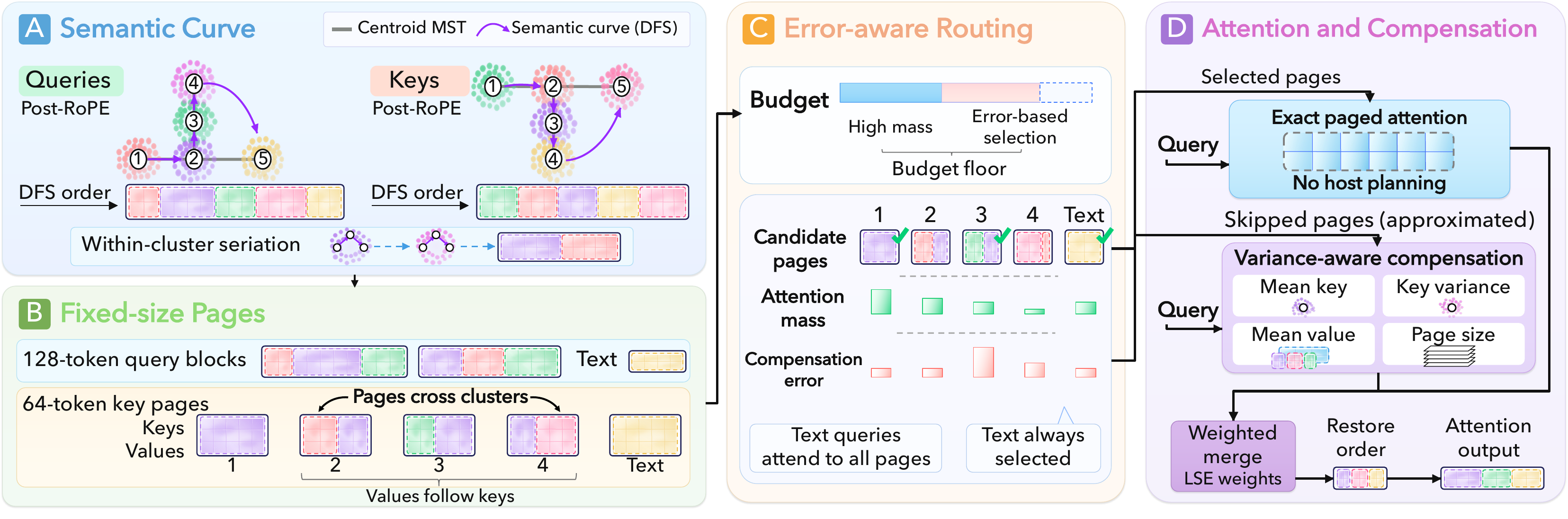}
  \caption{{Overview of \method{} for a single attention head.}
    \textbf{(a)}~Post-RoPE queries and keys are clustered, ordered via MST traversal, and seriated within clusters to construct semantic curves.
    \textbf{(b)}~The resulting curves are partitioned into fixed-size query blocks and key pages.
    \textbf{(c)}~Each query block selects key pages with high attention mass or large compensation error.
    \textbf{(d)}~Exact attention on selected pages is merged with skipped-page summaries, and the original query order is restored.}
  \label{fig:overview}
  \vspace{-3mm}
\end{figure*}

\noindent\textbf{Video self-attention.}
Consider a single self-attention head over $N$ tokens (\eg, $118{,}800$ video plus text tokens at 720p in HunyuanVideo).
For tokens $i, t \in \{1, \dots, N\}$, let $\mathbf{q}_i, \mathbf{k}_t, \mathbf{v}_t \in \mathbb{R}^D$ be the query, key, and value vectors after optional QK-normalization and RoPE~\cite{su2024roformer}.
With scale $s = 1/\sqrt{D}$ and logits $\ell_{it} = s\,\mathbf{q}_i^\top\mathbf{k}_t$, dense attention computes the output $\mathbf{o}_i \in \mathbb{R}^D$ at query $i$ as
\begin{equation}
  \mathbf{o}_i = \frac{\sum_{t=1}^{N} e^{\ell_{it}}\,\mathbf{v}_t}{\sum_{t=1}^{N} e^{\ell_{it}}}.
  \label{eq:dense_attn}
\end{equation}
Evaluating all $N^2$ pairs (\eg, $1.4 \times 10^{10}$ per head in HunyuanVideo) across layers and steps consumes $68\text{--}83\%$ of 720p denoising latency.
Training-free sparse attention restricts computation to a subset of pairs without weight updates, yet omitting unselected keys biases both the numerator and normalizer in \cref{eq:dense_attn}, while classifier-free guidance~\cite{ho2022classifier} magnifies inter-pass error differences and causes object and motion drift relative to the dense baseline.

\noindent\textbf{Why token order governs sparse fidelity.}
Because summation over all $N$ tokens is permutation-invariant, reordering post-RoPE queries and keys (without reapplying RoPE) leaves dense attention unchanged once query order is restored.
Conversely, block-sparse attention relies on contiguous GPU tiles: adjacent queries form blocks sharing one routing decision over contiguous key--value pages, while skipped pages use compact summaries.
Coherent blocks and pages keep shared routing and summaries accurate, whereas mixing dissimilar tokens degrades both (\eg, native $(t,h,w)$ raster pages drop $7.14$\,dB in PSNR).

\noindent\textbf{Semantic clusters \vs hardware tiles.}
\phantomsection\label{sec:method_geometry}%
How can we construct coherent blocks and pages in dynamic videos?
Position-only layouts such as 3D space-filling curves~\cite{zhang2025jenga,hu2026dfsattn} group nearby coordinates regardless of content, mixing foreground and background across object boundaries and fast motion.
Following feature-clustering methods~\cite{yang2025svg2,zhou2026svg}, we instead group tokens by post-RoPE feature similarity, capturing both content and relative position even across non-contiguous grid locations.
Yet natural video clusters vary widely in size (from small moving details to large uniform backgrounds) and clash with uniform GPU tiles, while forcing predetermined sizes during partitioning~\cite{nordenram2026clusterattention,chen2026mc} splits coherent regions and merges unrelated residuals.
We must therefore decouple semantic clustering from fixed-size execution while preserving skipped-page mass and consistency across guidance passes.

\section{\method}
\label{sec:method}

\method{} has three components (\cref{fig:overview}; pseudocode in the supplementary material):
(i)~\emph{semantic curves} arrange feature clusters and their boundary tokens into a coherent 1D ordering so that fixed-size query blocks and key pages can freely cross cluster boundaries;
(ii)~\emph{variance-aware page compensation and routing} correct the Jensen underestimation of centroid summaries via within-page key variance and route exact attention to high-error pages; and
(iii)~\emph{CFG-coherent routing} aligns both CFG passes using a shared pass-averaged curve and union page mask to reduce the inter-pass mismatch amplified by guidance.

\subsection{Semantic curve construction}
\label{sec:method_curve}
\label{sec:method_cluster}

For each attention head, we partition post-RoPE video queries and keys separately into $C_q=512$ and $C_k=1024$ clusters with centroids $\{\boldsymbol{\mu}_c\}_{c=1}^{C}$ via $k$-means~\cite{lloyd1982least}.
When slicing the ordered sequence into query blocks of size $B_q=128$ and key pages of size $B_k=64$ (setting $C_k=2C_q$ to match $B_q=2B_k$, yielding $\approx 1.8$ units per cluster on HunyuanVideo and $\approx 1.2$ on Wan2.2), up to $55\%$ (HunyuanVideo) and $87\%$ (Wan2.2) of blocks and pages can straddle a cluster boundary (combinatorial upper bounds).
Keeping these units coherent requires two properties: adjacent clusters must be similar, and tokens meeting at their shared boundary must transition smoothly.

\noindent\textbf{Global cluster ordering via MST.}
To order similar clusters adjacently with minimal overhead, we construct a minimum spanning tree (MST) over the centroids $\{\boldsymbol{\mu}_c\}_{c=1}^{C}$ via Prim's algorithm~\cite{prim1957shortest} under Euclidean distances $\|\boldsymbol{\mu}_a-\boldsymbol{\mu}_b\|_2$.
A deterministic depth-first preorder traversal visits child nodes in ascending order of edge weight, assigning each cluster a curve position $r(c)\in\{1,\dots,C\}$.
Visiting closer children first traverses the nearest subtree immediately after its parent before backtracking to more distant branches; akin to metric spanning-tree heuristics for the traveling salesman problem~\cite{rosenkrantz1977analysis}, this keeps consecutive clusters close in feature space apart from occasional branch jumps.
Unlike spectral seriation, which needs a per-head eigendecomposition, Prim's MST runs in one $O(C^2D)$ GPU pass.

\noindent\textbf{Interface smoothing via within-cluster seriation.}
Ordering the clusters places neighbours $c^-$ and $c^+$ on either side of cluster $c$ (at positions $r(c)-1$ and $r(c)+1$, clamped to $c$ at the two ends), yet leaves the tokens inside $c$ unordered at the two boundaries.
To align these boundaries, we compute the inter-cluster direction $\mathbf{d}_c = \boldsymbol{\mu}_{c^+}-\boldsymbol{\mu}_{c^-}$ and sort the tokens $\mathbf{x}$ of cluster $c$ in increasing order of the dot product $\mathbf{x}^\top\mathbf{d}_c$.
Expanding the squared distances from $\mathbf{x}$ to the two neighbouring centroids shows why one dot product suffices:
$  \|\mathbf{x}-\boldsymbol{\mu}_{c^+}\|_2^2 - \|\mathbf{x}-\boldsymbol{\mu}_{c^-}\|_2^2
  = -2\,\mathbf{x}^\top\mathbf{d}_c
  + \|\boldsymbol{\mu}_{c^+}\|_2^2 - \|\boldsymbol{\mu}_{c^-}\|_2^2.$
Within cluster $c$, the last two norm terms are constant across tokens; a larger $\mathbf{x}^\top\mathbf{d}_c$ therefore means that $\mathbf{x}$ leans further towards $\boldsymbol{\mu}_{c^+}$ relative to $\boldsymbol{\mu}_{c^-}$, so tokens leaning towards $c^-$ come first and those leaning towards $c^+$ come last.
Ordering clusters by $r(c)$ and sorting tokens within each cluster by $\mathbf{x}^\top\mathbf{d}_c$ defines the semantic curves for queries and keys (values follow keys), smoothing boundary-crossing pages.

\noindent\textbf{Warm-started updates across steps.}
Because attention features evolve gradually across denoising steps, we amortise both clustering and tree construction over time.
Centroids are initialised at step 0 with 50 Lloyd iterations from random token seeds and tracked at each subsequent step with a single warm-started iteration (centroid update followed by token reassignment; Wan2.2 re-initialises once when switching to its low-noise expert).
Warm-starting preserves cluster indices across steps, letting us reuse the $O(C^2D)$ MST order and rebuild it every $T_{\mathrm{ref}}=5$ steps while updating token assignments and seriation every step.

\subsection{Decoupled fixed-page execution}
\label{sec:method_blocks}

Ordering tokens along semantic curves completely decouples grouping from execution: we slice the reordered video queries into blocks $\mathcal{B}_b$ of size $B_q=128$ and the reordered keys and values into $P$ pages $\mathcal{P}_j$ of size $n_j=|\mathcal{P}_j|=B_k=64$ (except for a truncated final page), trading routing cost against selection granularity independently of cluster sizes.
Treating the permuted keys and values as a paged KV cache~\cite{kwon2023efficient}, we map each (head, query block) pair to a batch entry with page table $\mathcal{S}_b$ and evaluate exact attention via FlashAttention-3's paged-KV kernel~\cite{shah2024flashattention} before restoring the original query order.
Compared with our evaluated variable-cluster implementations (SVG2, SVG-EAR, and HVA~\cite{lee2026hypervattention}), fixed pages avoid padding at cluster boundaries, while page tables are built directly on the GPU without FlashInfer's host-synchronizing \texttt{plan()}~\cite{ye2025flashinfer}.
In HunyuanVideo's joint attention, text tokens follow video tokens, where text key pages are always selected and text query blocks attend to all pages; Wan2.2 instead uses video-only self-attention and dense cross-attention.

\subsection{Variance-aware compensation and routing}
\label{sec:method_comp}
\label{sec:method_select}

\noindent\textbf{Why centroid summaries underestimate page mass.}
In dense attention, page $j$'s contribution is weighted by its unnormalised softmax mass $\sum_{t\in\mathcal{P}_j}e^{\ell_{it}}$.
Prior methods~\cite{zhou2026svg,nordenram2026clusterattention} approximate skipped groups by replacing all keys and values in page $j$ with their means $(\bar{\mathbf{k}}_j,\bar{\mathbf{v}}_j)$.
However, because $s\,\mathbf{q}_i^\top\bar{\mathbf{k}}_j$ equals the mean page logit, Jensen's inequality implies that the centroid mass $n_j\exp(s\,\mathbf{q}_i^\top\bar{\mathbf{k}}_j)$ strictly underestimates the true page mass whenever the logits $\ell_{it}$ vary within the page: \eg if half the keys have logit $+1$ and half have $-1$, the mean logit yields $\exp(0)=1$, whereas the true average exponential is $\cosh(1)\approx 1.54$.

\begin{figure}[!htb]
  \centering
  \includegraphics[width=0.9\linewidth]{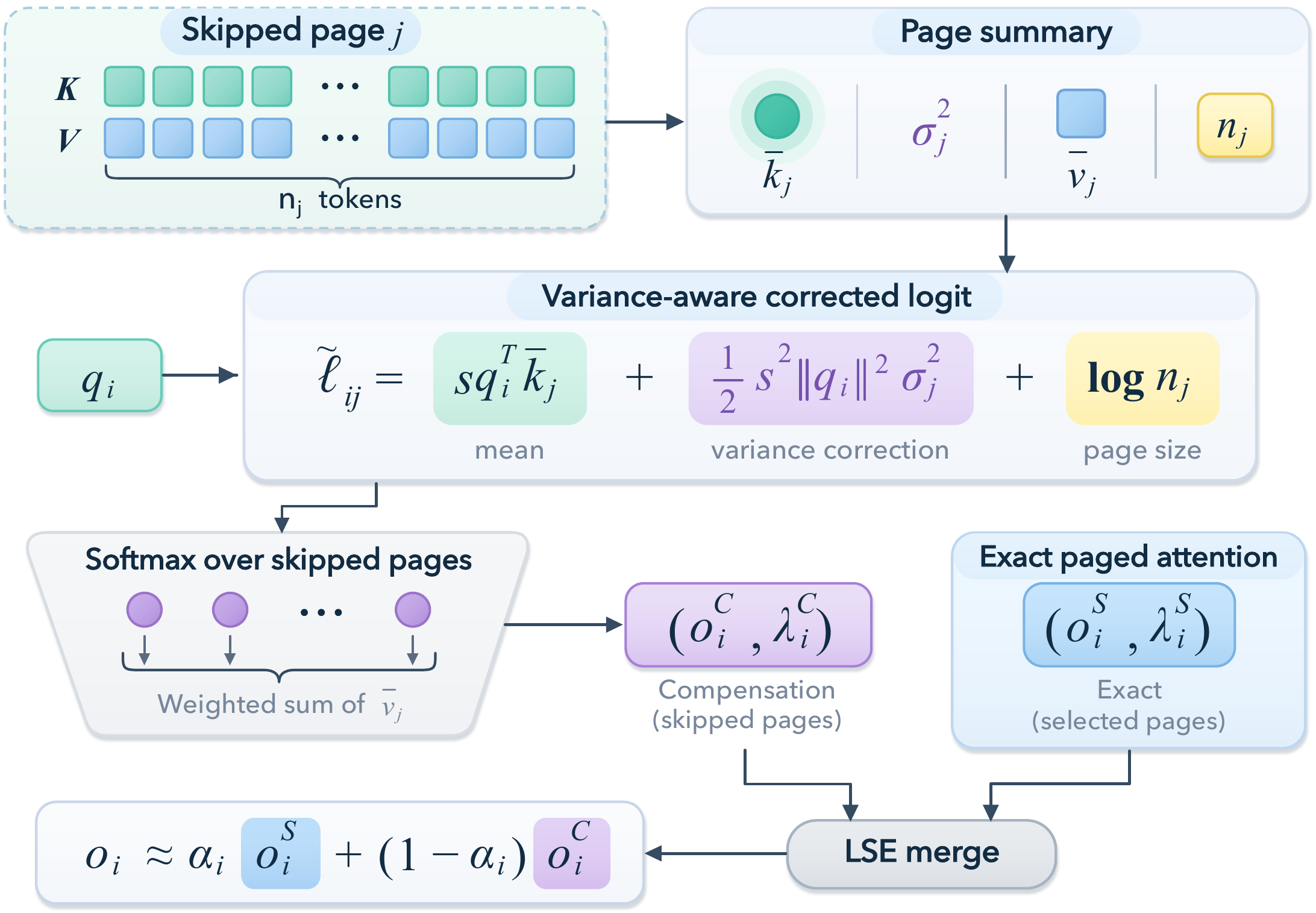}
  \vspace{-3mm}
  \caption{Page summaries compensate skipped attention.}
  \label{fig:compensation}
  \vspace{-2mm}
\end{figure}

\noindent\textbf{Second-order Gaussian mass correction.}
To correct this bias without per-channel covariances, we summarise each page by $(\bar{\mathbf{k}}_j,\bar{\mathbf{v}}_j)$ and its scalar key variance $\sigma_j^2=(n_jD)^{-1}\sum_{t\in\mathcal{P}_j}\|\mathbf{k}_t-\bar{\mathbf{k}}_j\|_2^2$, modelling page keys as isotropic Gaussian, $\mathbf{k}\sim\mathcal{N}(\bar{\mathbf{k}}_j,\sigma_j^2\mathbf{I})$.
Then $X=s\,\mathbf{q}_i^\top\mathbf{k}$ has variance $s^2\|\mathbf{q}_i\|_2^2\sigma_j^2$, matching the directional key variance on average over query directions with one scalar per page.
Using $\log\mathbb{E}[e^X]=\mathbb{E}[X]+\tfrac{1}{2}\operatorname{Var}(X)$, we represent skipped page $j$ by $\bar{\mathbf{v}}_j$ and a variance-corrected logit (\cref{fig:compensation})
\begin{equation}
  \tilde{\ell}_{ij} =
  s\,\mathbf{q}_i^\top\bar{\mathbf{k}}_j
  + \tfrac{1}{2}s^2\|\mathbf{q}_i\|_2^2\sigma_j^2
  + \log n_j.
  \label{eq:comp_logit}
\end{equation}
For Gaussian keys with known mean and variance, $e^{\tilde{\ell}_{ij}}$ equals the expected page mass; with per-page sample statistics, it is a moment-matched approximation of $\sum_{t\in\mathcal{P}_j}e^{\ell_{it}}$.
Over skipped pages $j\notin\mathcal{S}_b$, a fused Triton kernel~\cite{tillet2019triton} computes one dot product per page to obtain
\begin{equation}
  \lambda^{\mathrm{comp}}_i = \log\sum_{j\notin\mathcal{S}_b}e^{\tilde{\ell}_{ij}},
  \quad
  \mathbf{o}^{\mathrm{comp}}_i = \sum_{j\notin\mathcal{S}_b}e^{\tilde{\ell}_{ij}-\lambda^{\mathrm{comp}}_i}\,\bar{\mathbf{v}}_j,
  \label{eq:comp_out}
\end{equation}
and merges them with exact attention $(\mathbf{o}^{\mathcal{S}}_i,\lambda^{\mathcal{S}}_i)$ by partial softmax~\cite{dao2022flashattention}: $\hat{\mathbf{o}}_i = \big(e^{\lambda^{\mathcal{S}}_i}\mathbf{o}^{\mathcal{S}}_i + e^{\lambda^{\mathrm{comp}}_i}\mathbf{o}^{\mathrm{comp}}_i\big) / \big(e^{\lambda^{\mathcal{S}}_i} + e^{\lambda^{\mathrm{comp}}_i}\big)$, recovering dense attention if all pages are selected.

\begin{figure}[!htb]
  \centering
  \includegraphics[width=0.85\linewidth]{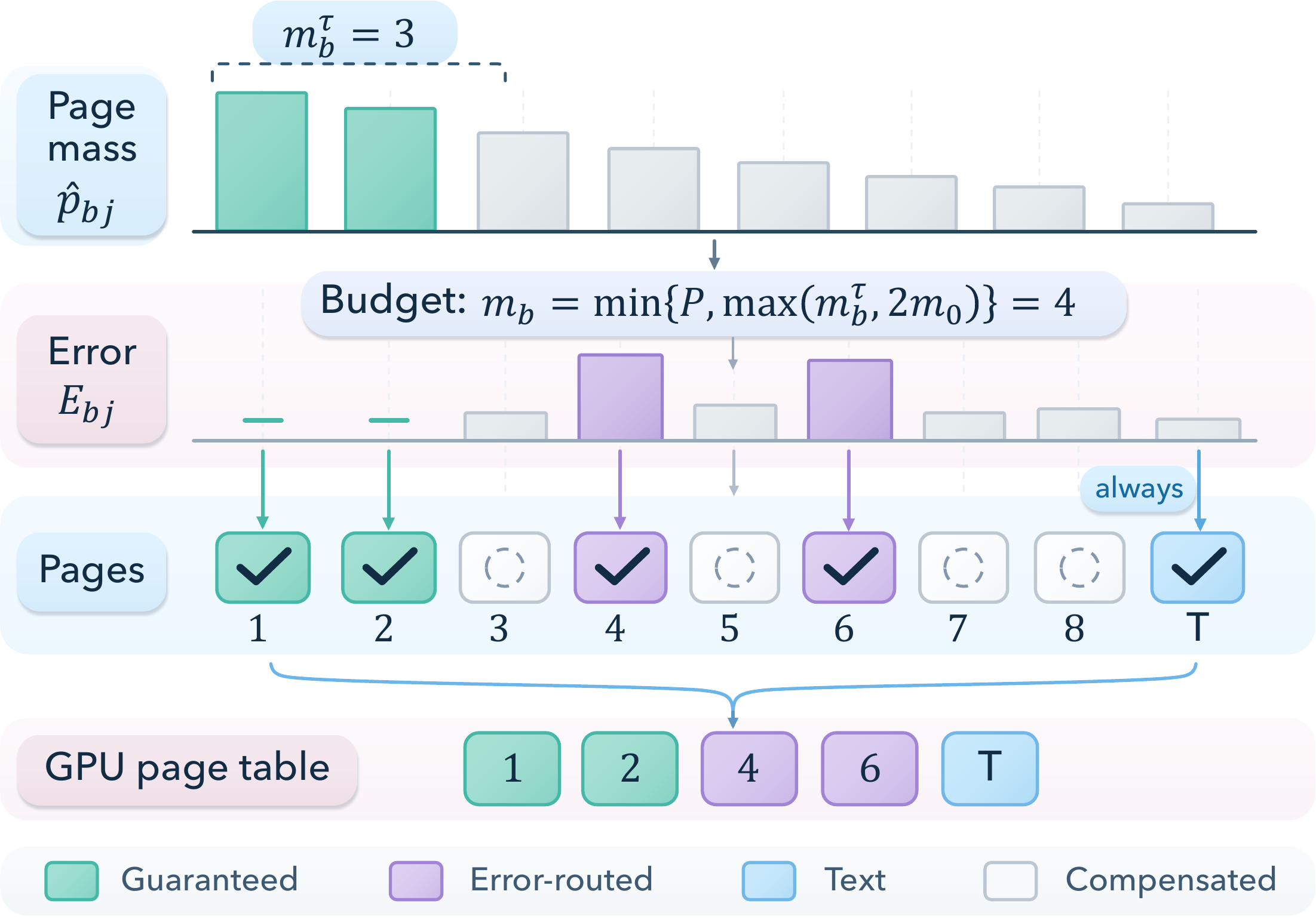}
  \vspace{-3mm}
  \caption{Page selection combines mass and error.}
  \label{fig:selection}
  \vspace{-2mm}
\end{figure}

\noindent\textbf{Error-aware routing on fixed pages.}
Compensation shifts what exact attention must compute (\cref{fig:selection}): it captures high-mass pages with nearly uniform tokens, whereas a moderate-mass page can leave a large residual when its attention weights co-vary with diverse values or its keys are non-Gaussian, and then needs exact attention.

For query block $b$ with mean $\bar{\mathbf{q}}_b$, we first scan mean-key probabilities $\hat{p}_{bj}=\operatorname{softmax}_j(s\,\bar{\mathbf{q}}_b^\top\bar{\mathbf{k}}_j)$ as in SVG2~\cite{yang2025svg2} to find the fewest top video pages $m^{\tau}_b\ge m_0$ reaching cumulative mass $\tau$, with floor $m_0=\lfloor\rho P\rfloor$.
Setting the budget to $m_b=\min\{P,\max(m^{\tau}_b,2m_0)\}$ guarantees the top $m_0$ high-mass pages while reserving at least $m_0$ slots for error-based selection even when attention is peaked.
The remaining $m_b-m_0$ slots select the unchosen video pages with the largest compensation error under $\bar{\mathbf{q}}_b$:
\begin{equation}
  E_{bj} = \sum_{t\in\mathcal{P}_j}
    \Big\|e^{s\,\bar{\mathbf{q}}_b^\top\mathbf{k}_t}\mathbf{v}_t
    - \tfrac{1}{n_j}e^{\tilde{\ell}_{bj}}\bar{\mathbf{v}}_j\Big\|_2^2,
  \label{eq:err}
\end{equation}
where $\tilde{\ell}_{bj}$ evaluates \cref{eq:comp_logit} at $\bar{\mathbf{q}}_b$.
By Cauchy--Schwarz, $n_j E_{bj}$ bounds the squared unnormalised numerator error on page $j$ at the block-mean query (see supplementary material).
$E_{bj}$ is therefore a conservative routing score rather than the output error: it ignores the normaliser residual and stays positive when identical keys make mean-value compensation exact.
Because full video pages have equal size $n_j=B_k$, SVG-EAR's error-per-unit-cost rule~\cite{zhou2026svg} simplifies to direct top-$(m_b-m_0)$ selection by $E_{bj}$.

\subsection{CFG-coherent routing}
\label{sec:method_cfg}

\noindent\textbf{From single-pass accuracy to guided fidelity.}
The components above minimize single-pass error, which suffices for embedded-guidance models (\eg, HunyuanVideo).
Under classifier-free guidance (CFG)~\cite{ho2022classifier}, however, Wan2.2 combines conditional ($\mathrm{cond}$) and unconditional ($\mathrm{unc}$) outputs with scale $g > 1$ as $\mathbf{y}^{\mathrm{CFG}} = \mathbf{y}^{\mathrm{unc}} + g(\mathbf{y}^{\mathrm{cond}} - \mathbf{y}^{\mathrm{unc}})$.
Pass errors $\mathbf{e}^{\mathrm{cond}}$ and $\mathbf{e}^{\mathrm{unc}}$ thus yield the guided error
\begin{equation}
  \mathbf{e}^{\mathrm{CFG}} = \mathbf{e}^{\mathrm{unc}} + g\big(\mathbf{e}^{\mathrm{cond}} - \mathbf{e}^{\mathrm{unc}}\big),
  \label{eq:cfg_err}
\end{equation}
where $g$ scales the \emph{error mismatch} $\mathbf{e}^{\mathrm{cond}} - \mathbf{e}^{\mathrm{unc}}$ within a layer (abstracting away non-linear cross-layer propagation): aligned pass errors ($\mathbf{e}^{\mathrm{cond}} \approx \mathbf{e}^{\mathrm{unc}}$) cancel the $g$-multiplied term ($\mathbf{e}^{\mathrm{CFG}} \approx \mathbf{e}^{\mathrm{unc}}$), whereas uncorrelated errors are magnified.
Consequently, running \method separately per pass (\emph{independent routing}) builds distinct data-dependent curves and skips different pages, decorrelating the two passes' errors; despite achieving the lowest single-pass error in our saved-input diagnostic (\cref{sec:exp_cfg}), \method suffers from $g$-amplified error mismatch.
Conversely, reusing the conditional layout across both passes as in HVA~\cite{lee2026hypervattention} inflates deep-layer error in the same diagnostic where the conditional and unconditional features diverge.

\noindent\textbf{Pass-averaged curve and union page selection.}
We propose \emph{CFG-coherent routing} to align the two passes' errors while preserving the pages required by each pass.
First, we batch both passes into one call and average each video token's conditional and unconditional queries (and likewise its keys) across the two passes to construct \emph{one shared query curve and one shared key curve}, slicing both passes into identical query blocks $\mathcal{B}_b$ and key pages $\mathcal{P}_j$.
Second, on this shared page grid, the passes run error-aware routing on their own features to select page sets $\mathcal{S}^{\mathrm{cond}}_b$ and $\mathcal{S}^{\mathrm{unc}}_b$ for block $b$, and both execute the combined page table
\begin{equation}
  \mathcal{S}_b = \mathcal{S}^{\mathrm{cond}}_b \cup \mathcal{S}^{\mathrm{unc}}_b.
  \label{eq:cfg_union}
\end{equation}
Third, pass averaging is used \emph{only} for token ordering: during exact paged attention and skipped-page compensation, each pass still uses its own queries, keys, values, and page statistics.
Because pages have fixed sizes, the union reduces to an elementwise mask OR.
Moreover, constructing clusters and curves once per step rather than twice more than offsets the $1.1$--$1.3$ percentage points of extra density, making CFG-coherent routing faster overall (batching leaves dense outputs unchanged at $\approx 1\%$ extra runtime).

\section{Experiments}
\label{sec:exp}

\begin{table*}[!t]
  \centering
  \captionsetup{singlelinecheck=false}
  \caption{{Quality and efficiency} on 50 test prompts per setting.
    PSNR, SSIM and LPIPS (AlexNet) are measured against the dense video; $n$: video tokens.
    Superscripts: difference from the strongest fidelity baseline (SVG-EAR on T2V, HVA on I2V; \textcolor{tabboost}{green}: better, \textcolor{tabdrop}{red}: worse, \textcolor{vizsecondary}{grey}: tie).
    \textsuperscript{$\dagger$}Method-specific density accounting.
    \textbf{Bold}: best sparse result per group; \underline{underline}: cluster-based runner-up.}
  \label{tab:main}
  \vspace{-3mm}
  \begingroup
  \footnotesize
  \setlength{\tabcolsep}{3.5pt}
  \renewcommand{\arraystretch}{1.02}
  \begin{tabular}{@{\hspace{1pt}}llccccccc@{\hspace{1pt}}}
    \toprule
    \multicolumn{2}{@{\hspace{5pt}}l}{\textbf{Method}} & \textcolor{HdrOverall}{\textbf{Year}} & \multicolumn{4}{c}{\textcolor{HdrQuality}{\textbf{Quality}}} & \multicolumn{2}{c}{\textcolor{HdrEfficiency}{\textbf{Efficiency}}} \\
    \cmidrule(lr){4-7} \cmidrule(lr){8-9}
    & & & \textbf{PSNR}$\uparrow$ & \textbf{SSIM}$\uparrow$ & \textbf{LPIPS}$\downarrow$ & \textbf{VBench}$\uparrow$ & \textbf{Density}$\downarrow$ & \textbf{Speedup}$\uparrow$ \\
    \specialrule{\lightrulewidth}{\aboverulesep}{0pt}
    \rowcolor{ClosedSourceBg}\multicolumn{9}{@{\hspace{5pt}}l}{\modelgroup{closedsourcecolor}{HunyuanVideo (13B, text-to-video, 129 frames, 720p, $n = 118{,}800$)}} \\
    \multicolumn{2}{@{\hspace{5pt}}l}{Dense} & --    & --    & --    & --    & 82.82 & 100\% & 1$\times$ \\
    \specialrule{\lightrulewidth}{1pt}{1pt}
    \multirow{2}{*}{\textit{Position}} & SpargeAttn~\cite{zhang2025spargeattn} & 2025 & \bestscore{28.21} & \bestscore{0.889} & \bestscore{0.097} & \bestscore{82.88} & 30.1\%\textsuperscript{$\dagger$} & \bestscore{2.15}$\times$ \\
    & Jenga~\cite{zhang2025jenga} & 2025 & 28.13 & \bestscore{0.889} & 0.098 & 82.71 & 19.7\%\textsuperscript{$\dagger$} & 1.85$\times$ \\
    \specialrule{\lightrulewidth}{1pt}{1pt}
    \multirow{4}{*}{\textit{Cluster}} & SVG2~\cite{yang2025svg2} & 2025 & 32.61 & 0.936 & 0.051 & 82.63 & 26.5\%\textsuperscript{$\dagger$} & \secondscore{1.68}$\times$ \\
    & SVG-EAR~\cite{zhou2026svg} & 2026 & \secondscore{35.14} & \secondscore{0.953} & \secondscore{0.035} & \bestscore{82.89} & 26.4\%\textsuperscript{$\dagger$} & 1.63$\times$ \\
    & HVA~\cite{lee2026hypervattention} & 2026 & 33.52 & 0.943 & 0.044 & 82.71 & 31.4\%\textsuperscript{$\dagger$} & 1.67$\times$ \\
    & \method (ours) & -- & \boost{\bestscore{36.90}}{+1.76} & \boost{\bestscore{0.963}}{+0.010} & \boost{\bestscore{0.027}}{-0.008} & \drop{\secondscore{82.79}}{-0.10} & 23.5\% & \boost{\bestscore{1.69}$\times$}{+0.06\times} \\
    \specialrule{\lightrulewidth}{\aboverulesep}{0pt}
    \rowcolor{OpenWeightBg}\multicolumn{9}{@{\hspace{5pt}}l}{\modelgroup{openweightcolor}{Wan2.2 (A14B, text-to-video, 81 frames, 720p, $n = 75{,}600$)}} \\
    \multicolumn{2}{@{\hspace{5pt}}l}{Dense} & --    & --    & --    & --    & 85.97 & 100\% & 1$\times$ \\
    \specialrule{\lightrulewidth}{1pt}{1pt}
    \multirow{2}{*}{\textit{Position}} & SpargeAttn~\cite{zhang2025spargeattn} & 2025 & 20.96 & 0.719 & 0.191 & 85.88 & 30.2\%\textsuperscript{$\dagger$} & \bestscore{1.76}$\times$ \\
    & Jenga~\cite{zhang2025jenga} & 2025 & \bestscore{22.65} & \bestscore{0.780} & \bestscore{0.144} & \bestscore{85.97} & 41.5\%\textsuperscript{$\dagger$} & 1.28$\times$ \\
    \specialrule{\lightrulewidth}{1pt}{1pt}
    \multirow{4}{*}{\textit{Cluster}} & SVG2~\cite{yang2025svg2} & 2025 & 22.80 & 0.783 & 0.141 & 85.80 & 33.6\%\textsuperscript{$\dagger$} & 1.34$\times$ \\
    & SVG-EAR~\cite{zhou2026svg} & 2026 & \secondscore{24.91} & \secondscore{0.848} & \bestscore{0.099} & 85.84 & 33.0\%\textsuperscript{$\dagger$} & 1.32$\times$ \\
    & HVA~\cite{lee2026hypervattention} & 2026 & 24.71 & 0.841 & \secondscore{0.104} & \secondscore{86.00} & 41.9\%\textsuperscript{$\dagger$} & \secondscore{1.37}$\times$ \\
    & \method (ours) & -- & \boost{\bestscore{25.39}}{+0.48} & \boost{\bestscore{0.851}}{+0.003} & \drop{\secondscore{0.104}}{+0.005} & \boost{\bestscore{86.02}}{+0.18} & 26.0\% & \boost{\bestscore{1.40}$\times$}{+0.08\times} \\
    \specialrule{\lightrulewidth}{\aboverulesep}{0pt}
    \rowcolor{OpenWeightBg}\multicolumn{9}{@{\hspace{5pt}}l}{\modelgroup{openweightcolor}{Wan2.2 (A14B, image-to-video, 81 frames, 720p, $n = 75{,}600$)}} \\
    \multicolumn{2}{@{\hspace{5pt}}l}{Dense} & --    & --    & --    & --    & 85.58 & 100\% & 1$\times$ \\
    \specialrule{\lightrulewidth}{1pt}{1pt}
    \multirow{2}{*}{\textit{Position}} & SpargeAttn~\cite{zhang2025spargeattn} & 2025 & 25.42 & 0.836 & 0.098 & \bestscore{85.85} & 30.2\%\textsuperscript{$\dagger$} & \bestscore{1.76}$\times$ \\
    & Jenga~\cite{zhang2025jenga} & 2025 & \bestscore{26.37} & \bestscore{0.851} & \bestscore{0.087} & 85.53 & 38.1\%\textsuperscript{$\dagger$} & 1.32$\times$ \\
    \specialrule{\lightrulewidth}{1pt}{1pt}
    \multirow{4}{*}{\textit{Cluster}} & SVG2~\cite{yang2025svg2} & 2025 & 23.72 & 0.773 & 0.141 & 85.20 & 29.9\%\textsuperscript{$\dagger$} & \secondscore{1.39}$\times$ \\
    & SVG-EAR~\cite{zhou2026svg} & 2026 & 25.68 & 0.832 & 0.102 & 85.27 & 29.4\%\textsuperscript{$\dagger$} & 1.36$\times$ \\
    & HVA~\cite{lee2026hypervattention} & 2026 & \secondscore{27.16} & \secondscore{0.867} & \secondscore{0.079} & \secondscore{85.80} & 37.0\%\textsuperscript{$\dagger$} & \bestscore{1.42}$\times$ \\
    & \method (ours) & -- & \boost{\bestscore{28.65}}{+1.49} & \boost{\bestscore{0.896}}{+0.029} & \boost{\bestscore{0.064}}{-0.015} & \boost{\bestscore{85.83}}{+0.03} & 24.8\% & \deltasup{vizsecondary}{\bestscore{1.42}$\times$}{0.00\times} \\
    \bottomrule
  \end{tabular}
  \endgroup
  \vspace{-2mm}
\end{table*}

\subsection{Experimental setup}
\label{sec:exp_setup}

\noindent\textbf{Models and protocol.}
We evaluate HunyuanVideo-T2V-13B~\cite{kong2024hunyuanvideo} ($129$ frames) and Wan2.2-T2V/I2V-A14B~\cite{wan2025wan,wan2025wan22} ($81$ frames) at $720\times1280$ in bf16 ($50$ steps) on one NVIDIA H20 per video.
All methods share a single processor shell with identical projections, normalization, RoPE, and FlashAttention-3~\cite{shah2024flashattention} for the dense reference and warm-up (first $10$ steps and first layer; $5$ steps in the ablations).
Clustering-based methods serve as our primary baselines because both rely on feature-similarity grouping to preserve dense-output fidelity, whereas position-based baselines illustrate the broader fidelity--speed trade-off. Full configurations are detailed in the suppmat.

\noindent\textbf{Benchmarks and metrics.}
Each task uses $50$ VBench/VBench-I2V test prompts~\cite{huang2024vbench,huang2025vbenchpp} (disjoint from the $48$ development prompts) at matched seeds.
We report PSNR, SSIM~\cite{wang2004image}, and LPIPS~\cite{zhang2018unreasonable} (AlexNet/VGG) against the dense reference alongside VBench ($5$ T2V / $9$ I2V dimensions), with paired differences given as mean $\pm$ standard error.
\emph{Speedup} averages per-prompt dense-to-sparse DiT latency ratios, including warm-up and overheads but excluding VAE decoding; \emph{density} measures the exact-attention fraction across sparse self-attention calls (\textsuperscript{$\dagger$}using method-specific baseline loggers).

\subsection{Main results: fidelity and speed}
\label{sec:exp_main}

At the evaluated operating points, clustering-based baselines generally achieve higher dense-output fidelity on text-to-video; image-to-video rankings are mixed.

\noindent\textbf{Single-pass generation (HunyuanVideo).}
On HunyuanVideo, which uses embedded guidance without a second pass, \method{} isolates our semantic-curve paged layout and variance-aware compensation/routing, reaching $36.90$\,dB PSNR, $0.963$ SSIM and $0.027$ LPIPS at $23.5\%$ density and $1.69\times$ speedup (\cref{tab:main}).
It outperforms SVG-EAR, the strongest fidelity baseline, by $+1.76\pm0.24$\,dB ($42$ of $50$ prompts; $+0.010\pm0.002$ SSIM, $-0.008\pm0.002$ LPIPS) at higher speed ($1.69\times$ \vs $1.63\times$) and lower reported density ($23.5\%$ \vs $26.4\%$\textsuperscript{$\dagger$}), while exceeding HVA by $+3.38\pm0.23$\,dB (all $50$ of $50$ prompts) and SVG2 by $+4.29$\,dB at matched speed ($1.67\times$ and $1.68\times$).

\noindent\textbf{Guided generation (Wan2.2).}
Transferred zero-shot from HunyuanVideo with CFG-coherent routing, \method{} achieves the highest PSNR and SSIM on both Wan2.2 tasks.
On text-to-video, \method{} reaches $25.39$\,dB at $1.40\times$ ($26.0\%$ density), improving over SVG-EAR ($1.32\times$) by $+0.48\pm0.14$\,dB ($39$ of $50$ prompts) and over HVA ($1.37\times$) by $+0.68\pm0.15$\,dB ($41$ of $50$ prompts); SSIM and LPIPS differences from SVG-EAR lie within two standard errors, with slightly lower mean AlexNet LPIPS for SVG-EAR ($0.099$ \vs $0.104$), so the T2V gain over SVG-EAR is resolved in PSNR and speed.
On image-to-video, \method{} leads on every fidelity metric ($28.65$\,dB PSNR, $0.896$ SSIM, $0.064$ LPIPS), surpassing HVA (strongest baseline) by $+1.49\pm0.14$\,dB ($47$ of $50$ prompts) at matched $1.42\times$ speedup and lower reported density ($24.8\%$ \vs $37.0\%$\textsuperscript{$\dagger$}), and exceeding SVG-EAR ($1.36\times$) by $+2.97\pm0.15$\,dB ($50$ of $50$ prompts).
Across all three tasks, \method{} gains $2.28$--$8.77$\,dB PSNR over 3D-curve Jenga and $3.23$--$8.69$\,dB over INT8/FP8 SpargeAttn (fastest at $1.76$--$2.15\times$), while all ranked methods stay within $0.4$ VBench points of dense attention despite visible content drift.

\subsection{Ablation study}
\label{sec:exp_ablation}
\begin{figure}[t]
  \centering
  \includegraphics{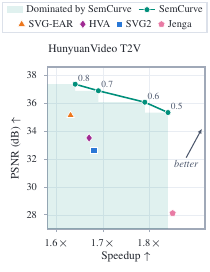}\hfill
\includegraphics{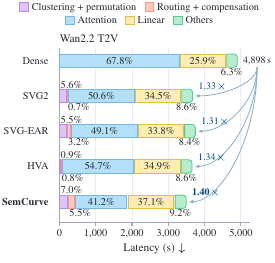}
\vspace{-3mm}
  \caption{Quality–speed trade-off and runtime breakdown on 720p text-to-video. \emph{Left:} PSNR--speed trade-off on HunyuanVideo (labels denote $\tau$ for \method{}; baselines use official operating points).
    \emph{Right:} Per-prompt latency breakdown on Wan2.2 T2V.}
\label{fig:efficiency}\label{fig:tradeoff}\label{fig:latency}
\vspace{-4mm}
\end{figure}

\begin{table}[!t]
  \centering
  \captionsetup{singlelinecheck=false}
\caption{{Ablation studies.}
    \textbf{(a--c)}~HunyuanVideo ($48$ dev prompts, VGG LPIPS; Full: \method{}-0.7).
    \textbf{(d)}~Wan2.2 ($50$ test prompts, AlexNet LPIPS; $e_{\mathrm{CFG}}$: relative guided attention error).
    $\Delta$PSNR: paired mean $\pm$ s.e.\ \vs ref.; \textsuperscript{$\dagger$}snapshot density.}
  \label{tab:ablation}
  \vspace{-3mm}
  \begingroup
  \footnotesize
  \setlength{\tabcolsep}{1.2pt}
  \renewcommand{\arraystretch}{1.02}
  \begin{tabular}{@{\hspace{1pt}}lccccc@{\hspace{1pt}}}
    \toprule
    \textbf{Variant} & \multicolumn{2}{c}{\textcolor{HdrQuality}{\textbf{Quality}}} & \multicolumn{2}{c}{\textcolor{HdrEfficiency}{\textbf{Efficiency}}} & \textcolor{HdrOverall}{$\boldsymbol{\Delta}$\textbf{PSNR}} \\
    \cmidrule(lr){2-3} \cmidrule(lr){4-5}
    & \textbf{PSNR}$\uparrow$ & \textbf{LPIPS}$\downarrow$ & \textbf{Dens.}$\downarrow$ & \textbf{Spd.}$\uparrow$ & \\
    \specialrule{\lightrulewidth}{\aboverulesep}{0pt}
    \rowcolor{ClosedSourceBg}\multicolumn{6}{@{\hspace{4pt}}l}{\modelgroup{closedsourcecolor}{(a) Token order}} \\
    Raster order                & 24.42 & 0.250     & 29.0\% & 1.87$\times$ & $-7.14{\scriptstyle\pm0.42}$ \\
    Random cluster order        & 27.72 & 0.214     & 24.2\% & 1.89$\times$ & $-3.84{\scriptstyle\pm0.39}$ \\
    MST, no seriation           & 30.97 & 0.152     & 23.6\% & 1.88$\times$ & $-0.59{\scriptstyle\pm0.27}$ \\
    MST + seriation             & \bestscore{31.56} & \bestscore{0.143} & 23.5\% & 1.85$\times$ & ref. \\
    \specialrule{\lightrulewidth}{\aboverulesep}{0pt}
    \rowcolor{OpenWeightBg}\multicolumn{6}{@{\hspace{4pt}}l}{\modelgroup{openweightcolor}{(b) Compensation and SVG-EAR bridge}} \\
    Top-$p$, no comp.           & 25.43 & 0.232     & 19.4\% & 2.11$\times$ & $-3.24{\scriptstyle\pm0.37}$ \\
    Top-$p$ + comp.             & \bestscore{28.67} & \bestscore{0.185} & 19.0\% & 2.03$\times$ & ref. \\
    \specialrule{\lightrulewidth}{1pt}{1pt}
    SVG-EAR~\cite{zhou2026svg}  & 29.66 & 0.160     & 26.2\%\textsuperscript{$\dagger$} & 1.76$\times$ & $-1.89{\scriptstyle\pm0.40}$ \\
    Full, mean only             & 29.97 & 0.156     & 23.6\% & 1.85$\times$ & $-1.59{\scriptstyle\pm0.42}$ \\
    Full, mean + var.           & \bestscore{31.56} & \bestscore{0.143} & 23.5\% & 1.85$\times$ & ref. \\
    \specialrule{\lightrulewidth}{\aboverulesep}{0pt}
    \rowcolor{ClosedSourceBg}\multicolumn{6}{@{\hspace{4pt}}l}{\modelgroup{closedsourcecolor}{(c) Routing budget (density $\approx$ 19\%)}} \\
    Top-$p$ + comp.             & 28.67 & 0.185     & 19.0\% & 2.03$\times$ & ref. \\
    EAR, floor $m_0$            & 28.58 & 0.185     & 19.0\% & 1.98$\times$ & $-0.09{\scriptstyle\pm0.16}$ \\
    EAR, floor $2m_0$           & \bestscore{30.47} & \bestscore{0.156} & 18.6\% & 1.97$\times$ & $+1.80{\scriptstyle\pm0.37}$ \\
    \specialrule{\lightrulewidth}{\aboverulesep}{0pt}
    \rowcolor{OpenWeightBg}\multicolumn{5}{@{\hspace{4pt}}l}{\modelgroup{openweightcolor}{(d) CFG routing on Wan2.2}} & \textcolor{HdrOverall}{$\boldsymbol{e_{\mathrm{CFG}}}\!\downarrow$} \\
    T2V, independent                 & 24.53 & 0.119     & 24.7\% & 1.38$\times$ & 0.083 \\
    T2V, independent, $\tau\!=\!0.8$ & 24.86 & 0.112     & 28.3\% & 1.34$\times$ & 0.079 \\
    T2V, CFG-coherent           & \bestscore{25.39} & \bestscore{0.104} & 26.0\% & \bestscore{1.40}$\times$ & \bestscore{0.053} \\
    \specialrule{\lightrulewidth}{1pt}{1pt}
    I2V, independent                 & 26.36 & 0.096     & 23.7\% & 1.39$\times$ & 0.145 \\
    I2V, independent, $\tau\!=\!0.8$ & 26.37 & 0.094     & 26.6\% & 1.35$\times$ & 0.139 \\
    I2V, CFG-coherent           & \bestscore{28.65} & \bestscore{0.064} & 24.8\% & \bestscore{1.42}$\times$ & \bestscore{0.065} \\
    \bottomrule
  \end{tabular}
  \endgroup
  \vspace{-3mm}
\end{table}

We ablate single-pass components on $48$ HunyuanVideo development prompts with $5$ dense steps (\cref{tab:ablation}a--c), and CFG routing on $50$ Wan2.2 test prompts and saved inputs. Compilation differences limit interpretation of $1$--$3\%$ timing changes; see supplementary material.

\noindent\textbf{Semantic curve layout.}
Slicing fixed $128\times64$ units from native $(t,h,w)$ raster order drops PSNR to $24.42$\,dB despite higher density ($29.0\%$; at width $80$, a $64$-token raster page forms a $1\times1\times64$ row strip rather than a 3D neighborhood, serving as a clustering-free lower bound).
Keeping clusters contiguous in a random order (where up to $55\%$ of blocks and pages cross cluster boundaries and mix unrelated tokens) reaches $27.72$\,dB ($24.2\%$).
Ordering clusters via MST preorder traversal adds $+3.25\pm0.37$\,dB ($44/48$ prompts), and within-cluster interface seriation adds $+0.59\pm0.27$\,dB ($\approx 2$\,s.e., $31/48$ prompts) to reach $31.56$\,dB at $23.5\%$ density.
Because all three settings share identical clusters, routing, and compensation, the total $+3.84\pm0.39$\,dB ($46/48$ prompts) gain comes from token ordering; as the random order is redrawn at each refresh, part of it may reflect the stability of the MST order.

\noindent\textbf{Variance-aware compensation and SVG-EAR bridge.}
Under top-$p$ selection, compensation adds $+3.24\pm0.37$\,dB ($41/48$ prompts) at matched density ($19.0\%$ \vs $19.4\%$).
Under the same $5$-dense-step protocol, replacing SVG-EAR's variable clusters ($29.66$\,dB, $1.76\times$) with fixed pages and mean-only compensation in \method{} reaches $29.97$\,dB at lower density ($23.6\%$ \vs $26.2\%$\textsuperscript{$\dagger$}) and higher speed ($1.85\times$), confirming that decoupling fixed pages from cluster boundaries preserves fidelity.
Adding our Gaussian key-variance correction to both the compensation logit and routing score contributes $+1.59\pm0.42$\,dB ($37/48$ prompts) at the same reported speedup, reaching $31.56$\,dB ($+1.89\pm0.40$\,dB over SVG-EAR on $39/48$ prompts).
On saved inputs, the analytic variance scale of $1$ achieves the lowest error among tested scales $\{0,0.5,1,2\}$ ($0.0190$ \vs $0.0251$ at $0$, without ruling out a finer optimum near $1$).

\noindent\textbf{Error-aware routing and $2m_0$ budget floor.}
At $\approx 19\%$ density, EAR with an $m_0$ floor matches top-$p$ selection ($-0.09\pm0.16$\,dB).
The $2m_0$-floor policy gains $+1.80\pm0.37$\,dB over top-$p$ and $+1.89\pm0.42$\,dB over the $m_0$-floor variant ($40/48$ prompts each) at comparable speed.
Because $\tau$ and $\rho$ also change, this comparison evaluates the overall budget policy rather than the floor alone; see \suppmat.

\noindent\textbf{CFG-coherent routing.}
\phantomsection\label{sec:exp_cfg}%
By \cref{eq:cfg_err}, guidance amplifies inter-pass error mismatch.
On eight saved expert--layer snapshots, independent routing attains the lowest single-pass error but exhibits weak inter-pass correlation ($\gamma=0.17$--$0.34$).
CFG-coherent routing cuts guided attention error by $1.3$--$3.5\times$ across seven of the eight snapshots (\cref{tab:ablation}d; see supplementary material).
End to end, it gains $+0.86\pm0.12$\,dB on T2V ($43/50$ prompts) and $+2.30\pm0.15$\,dB on I2V ($50/50$) over independent routing.
Moreover, shared clustering saves $2.7$\,s/step, outweighing the union mask's $1.1$--$1.3$ percentage points of extra density to improve overall speedup.

\subsection{Efficiency analysis}
\label{sec:exp_efficiency}

\noindent\textbf{Quality--speed trade-off.}
On HunyuanVideo, sweeping the cumulative mass threshold $\tau\in\{0.5,0.6,0.7,0.8\}$ spans from $35.34$\,dB at $1.84\times$ speedup to $37.37$\,dB at $1.64\times$, matching or outperforming the official operating point of every non-quantised baseline in both PSNR and speed.

\begin{table}[!t]
  \centering
  \captionsetup{singlelinecheck=false}
  \caption{Refresh interval $T_{\mathrm{ref}}$ on HunyuanVideo (steps 10--20), reporting mean relative attention error vs.\ dense (steps 11--20) and amortized construction time per call. \textbf{Bold}: default.}
  \label{tab:refresh}
  \vspace{-3mm}
  \begingroup
  \footnotesize
  \setlength{\tabcolsep}{3.3pt}
  \renewcommand{\arraystretch}{1.02}
  \begin{tabular*}{\columnwidth}{@{\hspace{4pt}\extracolsep{\fill}}lcccc@{\hspace{4pt}}}
    \toprule
    \textbf{Metric} & \textcolor{HdrOverall}{$\boldsymbol{T_{\mathrm{ref}} = 1}$} & \textcolor{HdrOverall}{$\boldsymbol{T_{\mathrm{ref}} = 2}$} & \textcolor{HdrOverall}{$\boldsymbol{T_{\mathrm{ref}} = 5}$} & \textcolor{HdrOverall}{$\boldsymbol{T_{\mathrm{ref}} = 10}$} \\
    \specialrule{\lightrulewidth}{\aboverulesep}{0pt}
    \rowcolor{ClosedSourceBg}\multicolumn{5}{@{\hspace{4pt}}l}{\modelgroup{closedsourcecolor}{Layer 10}} \\
    Error     & 0.0300 & 0.0301 & \bestscore{0.0302} & 0.0302 \\
    Time (ms) & 76.8   & 36.3   & \bestscore{18.2}   & 12.2 \\
    \specialrule{\lightrulewidth}{\aboverulesep}{0pt}
    \rowcolor{OpenWeightBg}\multicolumn{5}{@{\hspace{4pt}}l}{\modelgroup{openweightcolor}{Layer 40}} \\
    Error     & 0.0197 & 0.0195 & \bestscore{0.0194} & 0.0193 \\
    Time (ms) & 60.9   & 35.8   & \bestscore{16.9}   & 11.4 \\
    \bottomrule
  \end{tabular*}
  \endgroup
  \vspace{-3mm}
\end{table}

\noindent\textbf{Curve refresh.}
On saved consecutive HunyuanVideo inputs across two layers, refreshing the MST every $5$ steps rather than at every step cuts curve-construction time by $3.6$--$4.2\times$ with virtually unchanged attention error (\cref{tab:refresh}).

\noindent\textbf{Kernel regularity \vs overhead.}
Dense attention takes $67.8\%$ of DiT time on Wan2.2 T2V (\cref{fig:latency}) and $82.5\%$ on HunyuanVideo, capping zero-cost sparse speedup on H20 at $2.10\times$ and $2.85\times$.
Among clustering-based methods, \method{} achieves the lowest kernel cost per unit density ($1.01$--$1.02\times$ dense time \vs $1.11\times$ for HVA and $1.22$--$1.25\times$ for SVG2/SVG-EAR; see \suppmat) by avoiding $128\times96$ variable-cluster tile padding (alongside FA3 \vs FlashInfer backend differences), but incurs the largest overhead ($12.5\%$ and $14.4\%$ of DiT time, nearly constant across $\tau$), motivating kernel fusion.

\section{Conclusion}
\label{sec:conclusion}

We presented \method, a training-free attention method that orders post-RoPE query and key clusters along semantic curves so fixed-size blocks and pages remain coherent across cluster boundaries.
These pages support exact paged attention, variance-aware compensation and error-aware routing, while CFG-coherent routing shares curves and page selections to limit guided error amplification.
\method improves fidelity to dense generation at equal or higher speed than clustering-based baselines.
We will publicly release our code.

\noindent\textbf{Limitations.}
\phantomsection\label{sec:limitations}%
Preprocessing and compensation costs become more prominent at low densities.
Compact page summaries may be less accurate for heterogeneous features, and CFG-coherent routing currently uses batched passes.
We evaluate two model families at 720p on H20, with one seed per prompt and one CFG-coherent routing threshold.

\noindent\textbf{Future work.}
We will explore shared routing and compensation statistics, segmented seriation, kernel fusion and low-precision attention.
Directional key variance and key--value correlations could enrich page summaries, while adapting budgets and curve refreshes across heads, layers and denoising steps could improve efficiency.
Broader studies should vary models, video lengths, resolutions, GPUs, seeds, routing thresholds and guidance scales, and complement automated metrics with human assessment.

\clearpage 
\par 
{
    \small
    \bibliographystyle{ieeenat_fullname}
    \bibliography{main}
}

\clearpage
\setcounter{page}{1}
\renewcommand{\thepage}{S\arabic{page}}
\appendix
\maketitlesupplementary

\renewcommand{\dblfloatpagefraction}{0.8}
\makeatletter
\setlength{\@dblfptop}{0pt}
\makeatother

\section{Method details and analysis}
\label{sec:method_details}

\subsection{Implementation details}
\label{sec:impl}

\method is implemented in PyTorch, and every stage of an attention call runs on the GPU, including token permutations, block and page statistics, and page-table construction.
$k$-means uses the fused Triton assignment and update kernels of SVG2~\cite{yang2025svg2}, while Prim's algorithm, the routing error estimate, and the compensation and merge steps are custom Triton kernels~\cite{tillet2019triton}.
In Prim's MST and its depth-first preorder traversal, edge weights are evaluated with squared Euclidean distances (which preserve both the tree and child ordering by monotonicity), starting from root cluster $1$ with ties broken deterministically by smaller cluster index.
For within-cluster seriation, missing neighbours at $r(c)=1$ and $r(c)=C$ are clamped to $c$, giving $\mathbf{d}_c=\boldsymbol{\mu}_{c^+}-\boldsymbol{\mu}_c$ and $\mathbf{d}_c=\boldsymbol{\mu}_c-\boldsymbol{\mu}_{c^-}$, respectively.
Inside a cluster, sorting along $\mathbf{d}_c$ replaces the spatially coherent raster order with an inter-cluster direction that need not align with the cluster's main variance, which is consistent with its modest $+0.59\pm0.27$\,dB gain over MST ordering alone.

Across $928$ query blocks and $1{,}856$ full video pages on HunyuanVideo ($118{,}800=64\cdot1856+16$), and $591$ blocks and $1{,}181$ full plus one $16$-token page on Wan2.2 ($75{,}600=64\cdot1181+16$), the $511$ query-cluster and $1{,}023$ key-cluster boundaries imply that up to $55\%$ of units on HunyuanVideo and $87\%$ on Wan2.2 can cross at least one cluster boundary.
Selected pages are evaluated with the paged-KV interface of FlashAttention-3 (\texttt{flash\_attn\_with\_kvcache})~\cite{shah2024flashattention} using our GPU-resident page tables.
On HunyuanVideo, the $16$ trailing video tokens share a page with the first text tokens (counted as a text page); any partial final page is placed last in the page table and truncated via the per-entry KV cache sequence length so padded slots never enter the softmax.
In the routing kernel, subtracting each block's maximum logit before exponentiation rescales all $E_{bj}$ by a common positive factor for numerical stability without altering their ranking; its selections match a PyTorch reference on $99.97\%$ of saved-input comparisons (differing only from bf16 rounding).
HunyuanVideo runs in the \texttt{HunyuanVideoPipeline} of Diffusers~0.34 in bf16, with initial noise drawn from a CPU generator with seed $0$, and videos are saved at $24$\,fps.
\Cref{alg:semcurve} summarises one \method attention call; \cref{fig:compensation,fig:selection} in the main paper illustrate skipped-page compensation and page selection for a single query block.

\begin{algorithm}[t]
  \caption{One \method attention call per head.}
  \label{alg:semcurve}
  \footnotesize
  \begin{algorithmic}[1]
    \Require post-RoPE $\mathbf{Q}, \mathbf{K}, \mathbf{V}$; previous centroids and curve
    \Ensure attention output $\mathbf{O}$ in the original token order
    \AlgStage{Semantic curve}
    \For{$(\mathbf{X}, \boldsymbol{\Pi}) \in \{(\mathbf{Q}, \boldsymbol{\Pi}_q), (\mathbf{K}, \boldsymbol{\Pi}_k)\}$}
      \State $\{\boldsymbol{\mu}_c\} \gets$ one warm-started Lloyd iteration; reassign labels
      \If{refresh step (every $T_{\mathrm{ref}}$ steps)}
        \State $r(\cdot) \gets$ depth-first preorder of the MST over $\{\boldsymbol{\mu}_c\}$
      \EndIf
      \State $\boldsymbol{\Pi} \gets$ sort video tokens by $\big(r(c),\, \mathbf{x}^\top\mathbf{d}_c\big)$; append text
    \EndFor
    \State Permute $\mathbf{Q}$ by $\boldsymbol{\Pi}_q$, and $\mathbf{K}, \mathbf{V}$ by $\boldsymbol{\Pi}_k$
    \AlgStage{Fixed-size blocks, pages and selection}
    \State Cut into query blocks and key pages; compute $\bar{\mathbf{q}}_b, \bar{\mathbf{k}}_j, \bar{\mathbf{v}}_j, \sigma_j^2$
    \For{every query block $b$ \textbf{in parallel}}
      \State $m^{\tau}_b \gets$ fewest top pages by $\hat{p}_{bj}=\operatorname{softmax}_j(s\,\bar{\mathbf{q}}_b^\top\bar{\mathbf{k}}_j)$ reaching $\tau$ ($\ge m_0$)
      \State $m_b \gets \min\{P, \max(m^{\tau}_b, 2m_0)\}$ \Comment{budget}
      \State $\mathcal{S}_b \gets$ top-$m_0$ pages by $\hat{p}_{bj}$
      \State $\mathcal{S}_b \gets \mathcal{S}_b \cup{}$ top-$(m_b - m_0)$ remaining pages by $E_{bj}$ (\cref{eq:err})
      \State $\mathcal{S}_b \gets \mathcal{S}_b \cup{}$ text pages \Comment{all pages if $b$ has text}
      \State \textbf{if} CFG-coherent routing \textbf{then} $\mathcal{S}_b \gets \mathcal{S}^{\mathrm{cond}}_b \cup \mathcal{S}^{\mathrm{unc}}_b$
    \EndFor
    \AlgStage{Paged attention and compensation}
    \State $\mathbf{o}^{\mathcal{S}}_i, \lambda^{\mathcal{S}}_i \gets$ paged attention with page tables $\{\mathcal{S}_b\}$
    \State $\mathbf{o}^{\mathrm{comp}}_i, \lambda^{\mathrm{comp}}_i \gets$ compensation over pages $j \notin \mathcal{S}_b$ (\cref{eq:comp_logit,eq:comp_out})
    \State $\hat{\mathbf{o}}_i \gets \big(e^{\lambda^{\mathcal{S}}_i}\mathbf{o}^{\mathcal{S}}_i + e^{\lambda^{\mathrm{comp}}_i}\mathbf{o}^{\mathrm{comp}}_i\big) / \big(e^{\lambda^{\mathcal{S}}_i} + e^{\lambda^{\mathrm{comp}}_i}\big)$ \Comment{LSE merge}
    \State \Return $\mathbf{O}$, unpermuted by $\boldsymbol{\Pi}_q^{\top}$
  \end{algorithmic}
\end{algorithm}

\subsection{Properties of the page approximation}
\label{sec:analysis_details}

This subsection derives the elementary identities underlying our layout and compensation.
They motivate our approximation choices rather than providing an end-to-end guarantee on generated videos.

\noindent\textbf{Permutation and positional encoding.}
For row-wise softmax and permutation matrices $\boldsymbol{\Pi}_q,\boldsymbol{\Pi}_k$,
\begin{equation}
  \begin{aligned}
    &\operatorname{softmax}\!\left(s\boldsymbol{\Pi}_q\mathbf{Q}
      \mathbf{K}^{\top}\boldsymbol{\Pi}_k^{\top}\right)\\
    &\qquad=\boldsymbol{\Pi}_q
      \operatorname{softmax}(s\mathbf{Q}\mathbf{K}^{\top})
      \boldsymbol{\Pi}_k^{\top}.
  \end{aligned}
  \label{eq:permuted_softmax}
\end{equation}
Multiplying by $\boldsymbol{\Pi}_k\mathbf{V}$ gives $\operatorname{Attn}(\boldsymbol{\Pi}_q\mathbf{Q},\boldsymbol{\Pi}_k\mathbf{K},\boldsymbol{\Pi}_k\mathbf{V})=\boldsymbol{\Pi}_q\operatorname{Attn}(\mathbf{Q},\mathbf{K},\mathbf{V})$, establishing the permutation equivariance used in the main paper.
This identity applies to post-RoPE features: each token carries its original position-encoded vector through the permutation, whereas reapplying RoPE to the permuted memory indices would alter attention.
Specifically, write $\mathbf{x}_i=\mathbf{R}(\mathbf{p}_i)\tilde{\mathbf{x}}_i$ for pre-RoPE feature $\tilde{\mathbf{x}}_i$, video coordinate $\mathbf{p}_i$ and orthogonal rotary matrix $\mathbf{R}$.
Because RoPE preserves norms and satisfies $\mathbf{R}(\mathbf{p}_i)^\top\mathbf{R}(\mathbf{p}_j)=\mathbf{R}(\mathbf{p}_j-\mathbf{p}_i)$, positions enter $\|\mathbf{x}_i-\mathbf{x}_j\|_2$ solely through $\mathbf{x}_i^\top\mathbf{x}_j=\tilde{\mathbf{x}}_i^\top\mathbf{R}(\mathbf{p}_j-\mathbf{p}_i)\tilde{\mathbf{x}}_j$.
Post-RoPE distances thus depend jointly on content and relative position $\mathbf{p}_j-\mathbf{p}_i$, while high-frequency rotations keep feature distance non-monotone in grid distance.

\noindent\textbf{Within-block feature spread and shared routing.}
For query $\mathbf{q}_i$ in block $\mathcal{B}_b$ with mean $\bar{\mathbf{q}}_b$ and deviation $\boldsymbol{\delta}_i=\mathbf{q}_i-\bar{\mathbf{q}}_b$, Cauchy--Schwarz bounds the logit deviation from the block mean by $|s\,\boldsymbol{\delta}_i^\top\mathbf{k}_t|\leq s\,\|\boldsymbol{\delta}_i\|_2\,\|\mathbf{k}_t\|_2$ (and analogously for keys within page $\mathcal{P}_j$).
With QK-normalisation, $\|\mathbf{k}_t\|_2$ is nearly constant across tokens, so $\|\boldsymbol{\delta}_i\|_2$ controls the score deviation and bounds the softmax weight ratio between $\mathbf{q}_i$ and $\bar{\mathbf{q}}_b$ within $\exp\!\big(\pm2s\|\boldsymbol{\delta}_i\|_2\max_t\|\mathbf{k}_t\|_2\big)$.

\noindent\textbf{Exact correction to the page-mean logit.}
Define the centred logits $\xi_{it}=s\,\mathbf{q}_i^\top(\mathbf{k}_t-\bar{\mathbf{k}}_j)$ for $t\in\mathcal{P}_j$, so that $\sum_{t\in\mathcal{P}_j}\xi_{it}=0$.
The exact log page mass is then
\begin{equation}
  \begin{aligned}
    \log Z_{ij}
      &= \log n_j+s\,\mathbf{q}_i^\top\bar{\mathbf{k}}_j+h_{ij},\\
    h_{ij}
      &= \log\!\left(\frac{1}{n_j}
          \sum_{t\in\mathcal{P}_j}e^{\xi_{it}}\right)\geq 0,
  \end{aligned}
  \label{eq:exact_mass_correction}
\end{equation}
where non-negativity follows from Jensen's inequality.
For small centred logits, the leading second-order term is
\begin{equation}
  h_{ij}\approx \frac{1}{2n_j}\sum_{t\in\mathcal{P}_j}\xi_{it}^{2}
    =\frac{1}{2}s^2\mathbf{q}_i^\top
      \boldsymbol{\Sigma}_j\mathbf{q}_i,
  \label{eq:directional_variance}
\end{equation}
with page key covariance $\boldsymbol{\Sigma}_j=n_j^{-1}\sum_{t\in\mathcal{P}_j}(\mathbf{k}_t-\bar{\mathbf{k}}_j)(\mathbf{k}_t-\bar{\mathbf{k}}_j)^\top$.
Replacing $\boldsymbol{\Sigma}_j$ by the isotropic proxy $\sigma_j^2\mathbf{I}$, where $\sigma_j^2=\operatorname{tr}(\boldsymbol{\Sigma}_j)/D$, yields the variance correction in \cref{eq:comp_logit}.
Because $\lambda_{\min}(\boldsymbol{\Sigma}_j)\|\mathbf{q}_i\|_2^2\le\mathbf{q}_i^\top\boldsymbol{\Sigma}_j\mathbf{q}_i\le\lambda_{\max}(\boldsymbol{\Sigma}_j)\|\mathbf{q}_i\|_2^2$ and $\|\mathbf{q}_i\|_2^2\operatorname{tr}(\boldsymbol{\Sigma}_j)/D$ averages over query directions, the isotropic proxy is exact in expectation over isotropic query directions, while for a specific query it can differ by a factor between $D\lambda_{\min}(\boldsymbol{\Sigma}_j)/\operatorname{tr}(\boldsymbol{\Sigma}_j)$ and $D\lambda_{\max}(\boldsymbol{\Sigma}_j)/\operatorname{tr}(\boldsymbol{\Sigma}_j)$.

For a Gaussian population with known parameters, the directional second-order term equals the exact log exponential moment.
On a finite page, however, it remains an approximation even for Gaussian keys because $\bar{\mathbf{k}}_j$ and $\sigma_j^2$ are sample estimates.
For instance, with two i.i.d.\ scalar keys from $\mathcal{N}(0,1)$, $D=1$ (so $s=1$) and $q_i=1$, we have $\mathbb{E}[e^{\tilde{\ell}_{ij}}]=2\sqrt{2}\,e^{1/4}\approx3.63$, whereas $\mathbb{E}[Z_{ij}]=2e^{1/2}\approx3.30$.
The isotropic replacement introduces a further approximation; thus, although $h_{ij}\ge 0$, the estimated correction is not guaranteed to underestimate it.

\noindent\textbf{What mean values omit.}
For query $i$ and page $j$, let $Z_{ij}=\sum_{t\in\mathcal{P}_j}e^{\ell_{it}}$ be the exact page mass, $\mathbf{U}_{ij}=\sum_{t\in\mathcal{P}_j}e^{\ell_{it}}\mathbf{v}_t$ the exact unnormalised value sum, and $\tilde{Z}_{ij}=e^{\tilde{\ell}_{ij}}$, $\tilde{\mathbf{U}}_{ij}=\tilde{Z}_{ij}\bar{\mathbf{v}}_j$ their variance-compensated approximations.
Even with exact page mass, substituting the mean value leaves the residual
\begin{equation}
  \mathbf{U}_{ij}-Z_{ij}\bar{\mathbf{v}}_j
    =\sum_{t\in\mathcal{P}_j}
      e^{s\,\mathbf{q}_i^\top\mathbf{k}_t}
      (\mathbf{v}_t-\bar{\mathbf{v}}_j),
  \label{eq:value_residual}
\end{equation}
which vanishes when values are constant within the page or when weighted deviations cancel; small key spread alone does not guarantee this.
For the block-mean query $\bar{\mathbf{q}}_b$, the unnormalised numerator error $\tilde{\mathbf{U}}_{bj}-\mathbf{U}_{bj}=\sum_{t\in\mathcal{P}_j}\big(\tfrac{1}{n_j}e^{\tilde{\ell}_{bj}}\bar{\mathbf{v}}_j-e^{s\,\bar{\mathbf{q}}_b^\top\mathbf{k}_t}\mathbf{v}_t\big)$ satisfies $\|\tilde{\mathbf{U}}_{bj}-\mathbf{U}_{bj}\|_2\le\sqrt{n_jE_{bj}}$ by Cauchy--Schwarz, where $E_{bj}$ is the routing score in \cref{eq:err}.
Thus $E_{bj}$ upper-bounds the numerator residual in \cref{eq:page_error_bound} below at the block-mean query, while omitting the normaliser residual $|\tilde{Z}_{ij}-Z_{ij}|$.

\noindent\textbf{Normalised output error.}
For query $i$ in block $b$, let $\Delta\mathbf{U}_i=\sum_{j\notin\mathcal{S}_b}(\tilde{\mathbf{U}}_{ij}-\mathbf{U}_{ij})$ and $\Delta Z_i=\sum_{j\notin\mathcal{S}_b}(\tilde{Z}_{ij}-Z_{ij})$ denote the total numerator and normaliser residuals.
With $Z_i=\sum_j Z_{ij}$ and $\hat{Z}_i=Z_i+\Delta Z_i>0$, writing $\hat{\mathbf{o}}_i=(Z_i\mathbf{o}_i+\Delta\mathbf{U}_i)/(Z_i+\Delta Z_i)$ and subtracting $\mathbf{o}_i$ yields the exact identity
\begin{equation}
  \hat{\mathbf{o}}_i-\mathbf{o}_i
    =\frac{\Delta\mathbf{U}_i-\mathbf{o}_i\Delta Z_i}{\hat{Z}_i},
  \label{eq:normalized_residual}
\end{equation}
and hence
\begin{equation}
  \begin{aligned}
    \|\hat{\mathbf{o}}_i-\mathbf{o}_i\|_2
    \leq \frac{1}{\hat{Z}_i}\sum_{j\notin\mathcal{S}_b}
      \Big(&\|\tilde{\mathbf{U}}_{ij}-\mathbf{U}_{ij}\|_2\\
        &+\|\mathbf{o}_i\|_2\,|\tilde{Z}_{ij}-Z_{ij}|\Big).
  \end{aligned}
  \label{eq:page_error_bound}
\end{equation}
This identity shows why compensating only the numerator is insufficient and why a numerator-only routing score is not a full output-error bound.
The bound is explanatory rather than a computable routing certificate, as it depends on exact page contributions and the dense output.
When keys and values are constant within every uncomputed page, page variance vanishes and both approximations are exact; selecting all pages likewise recovers dense attention.

\section{Additional experiments}
\label{sec:additional_experiments}

We first detail the experimental setup and evaluation protocol, then present CFG-coherent routing analyses, ablation and sensitivity studies, qualitative and perceptual results, and efficiency measurements.

\begin{figure*}[p]
  \centering
  \includegraphics[width=0.79\textwidth, trim=0 8 0 9, clip]{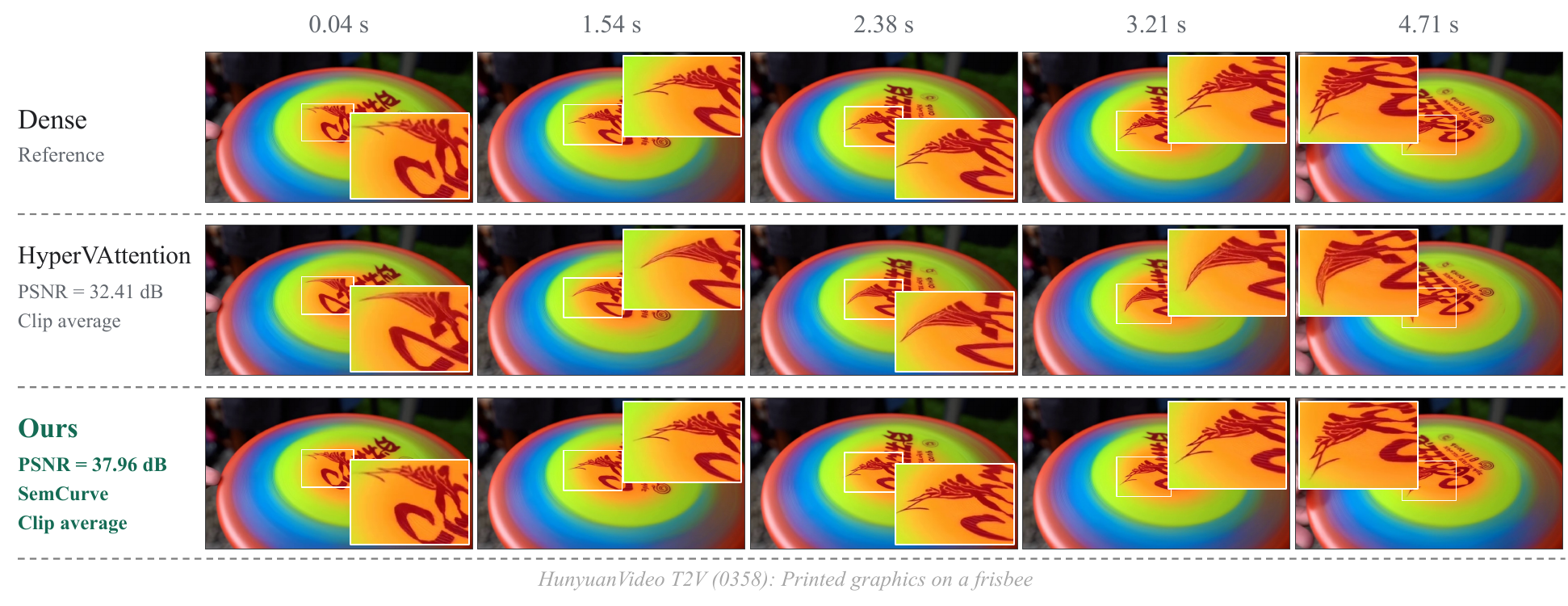}\\[2pt]
  \includegraphics[width=0.79\textwidth, trim=0 8 0 9, clip]{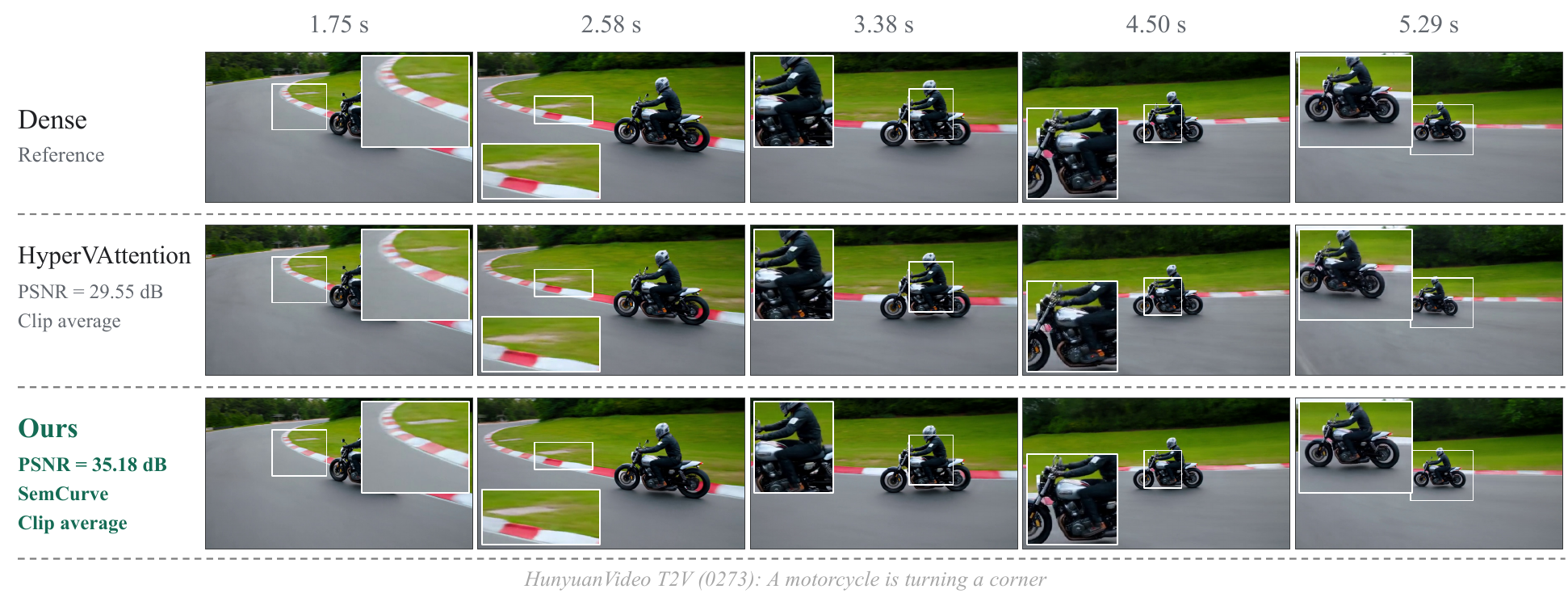}\\[2pt]
  \includegraphics[width=0.79\textwidth, trim=0 8 0 9, clip]{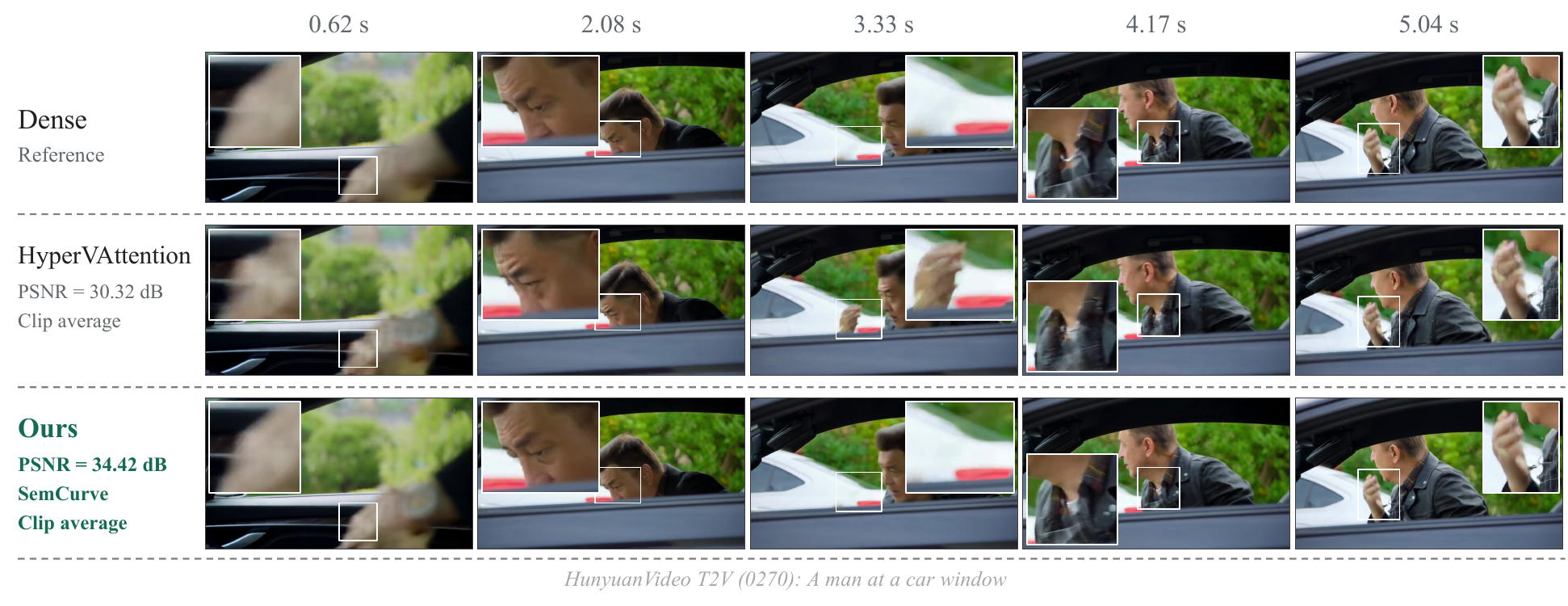}\\[2pt]
  \includegraphics[width=0.79\textwidth, trim=0 8 0 9, clip]{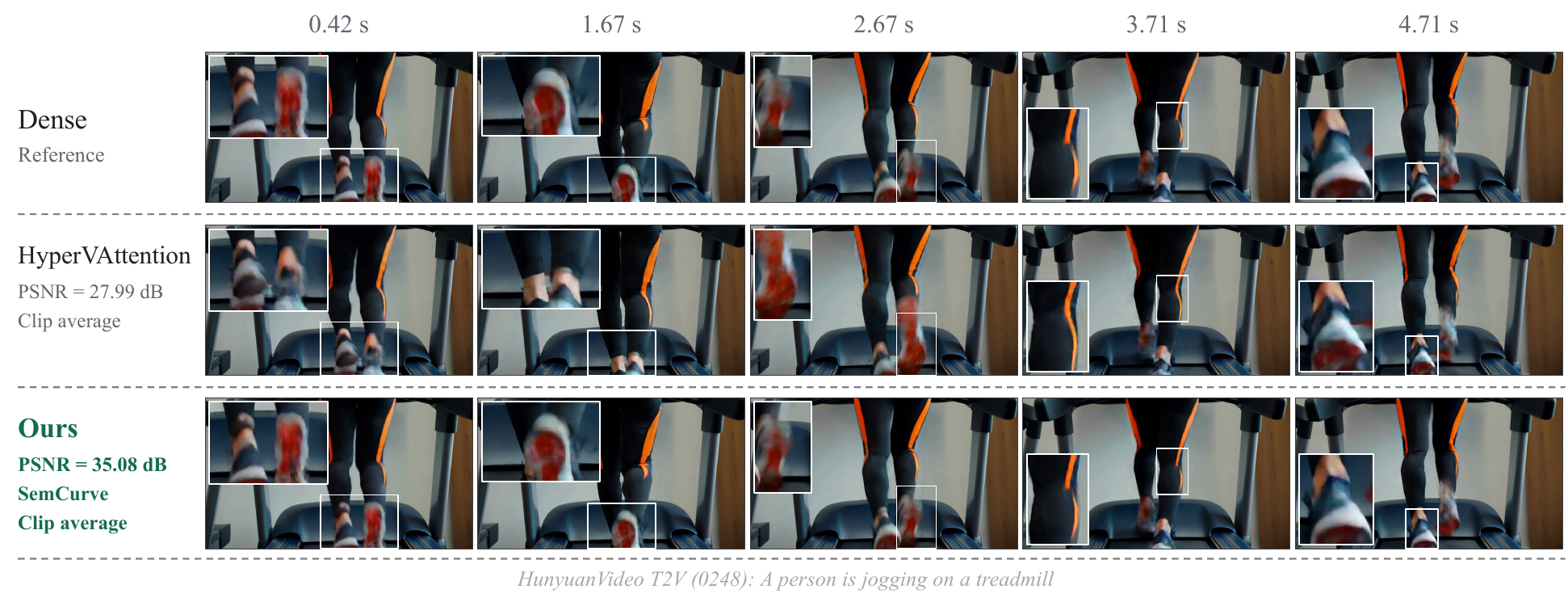}
  \caption{Dense attention, HVA~\cite{lee2026hypervattention} and \method ($\tau = 0.7$) on four HunyuanVideo prompts; PSNR covers each full clip.}
  \label{fig:qualitative_more}
\end{figure*}

\begin{figure*}[p]
  \centering
  \includegraphics[width=0.79\textwidth, trim=0 8 0 9, clip]{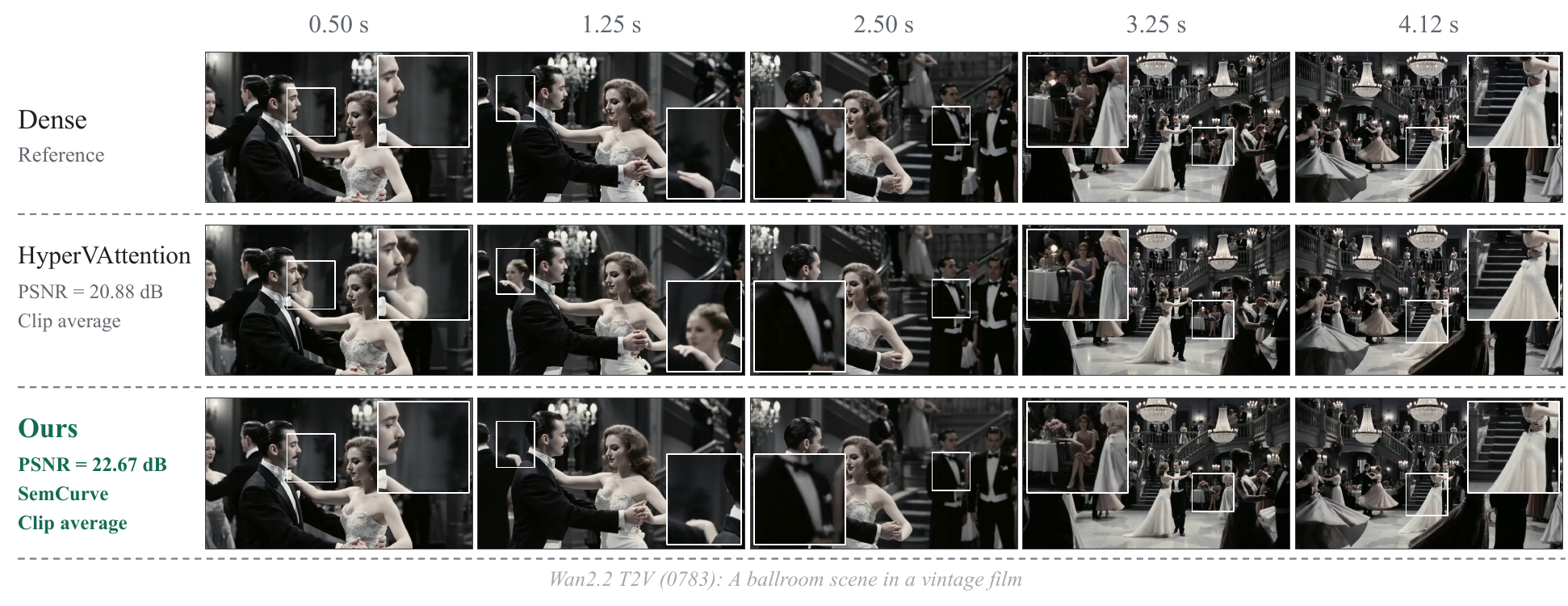}\\[2pt]
  \includegraphics[width=0.79\textwidth, trim=0 8 0 9, clip]{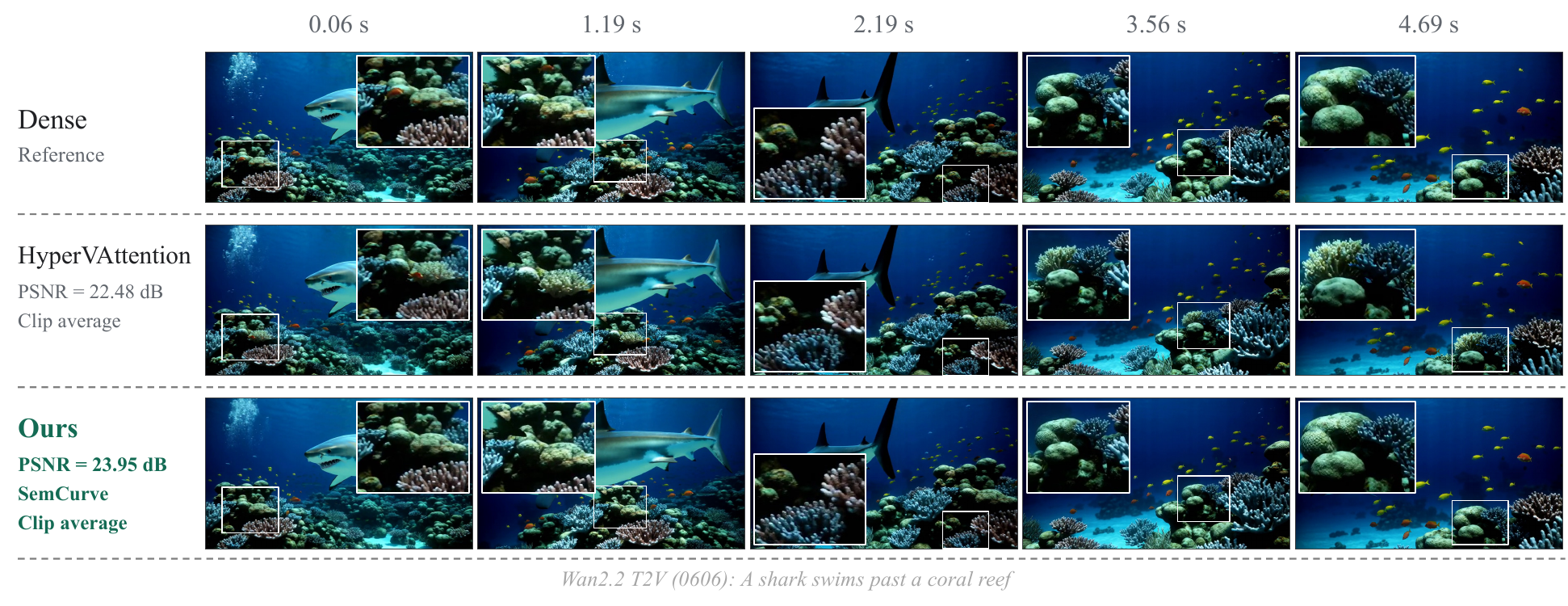}\\[2pt]
  \includegraphics[width=0.79\textwidth, trim=0 8 0 9, clip]{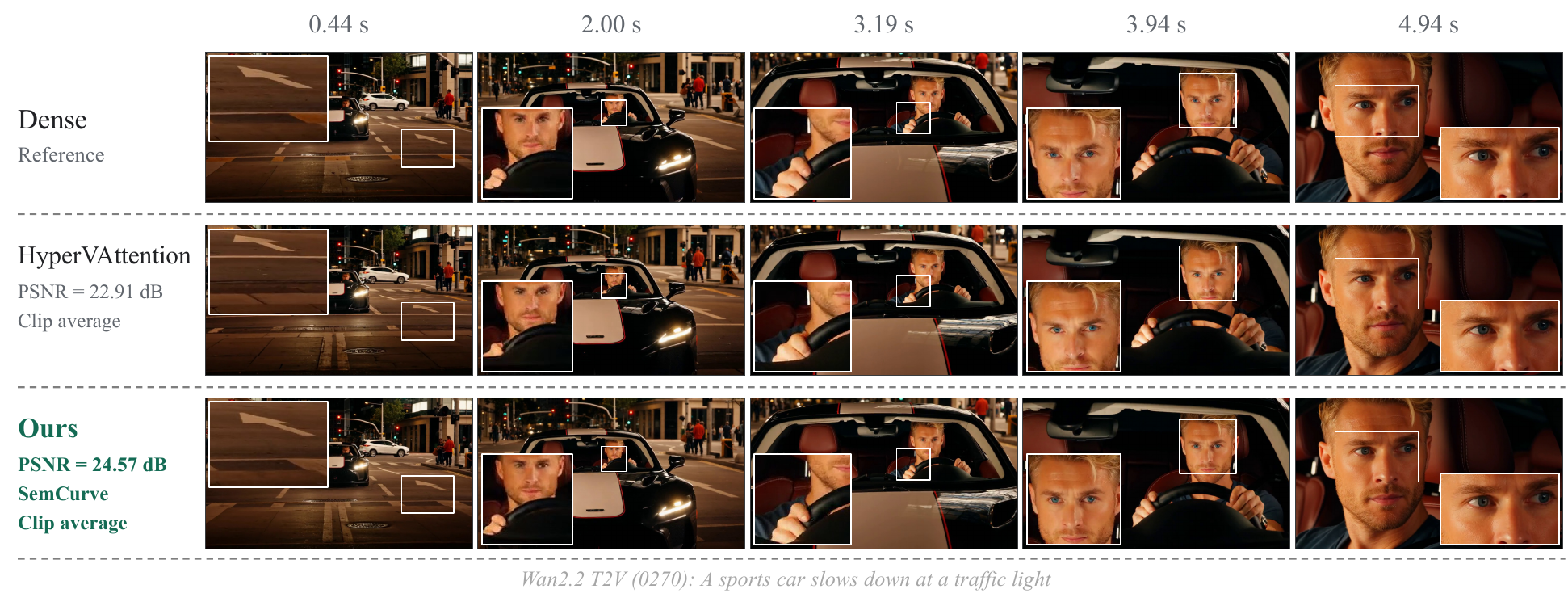}\\[2pt]
  \includegraphics[width=0.79\textwidth, trim=0 8 0 9, clip]{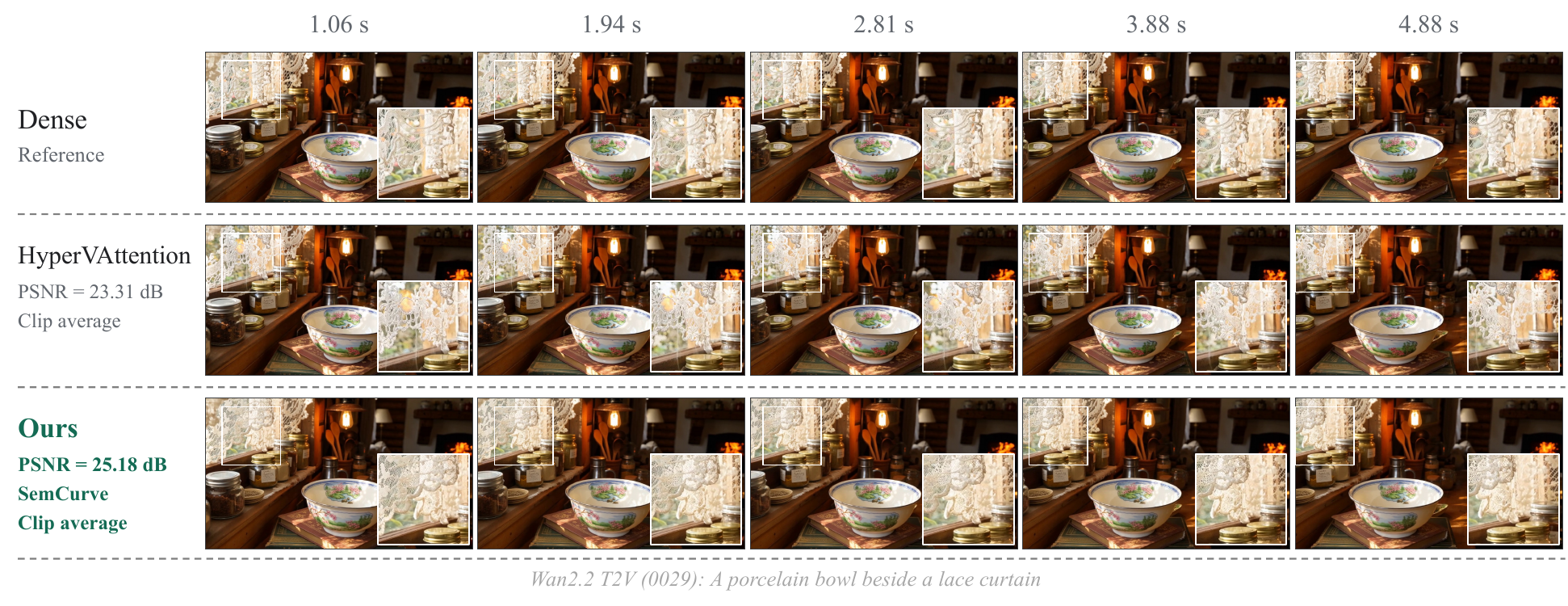}
  \caption{Dense attention, HVA~\cite{lee2026hypervattention} and \method on four Wan2.2 text-to-video prompts; PSNR covers each full clip.}
  \label{fig:qualitative_wan_t2v}
\end{figure*}

\begin{figure*}[p]
  \centering
  \includegraphics[width=0.79\textwidth, trim=0 8 0 9, clip]{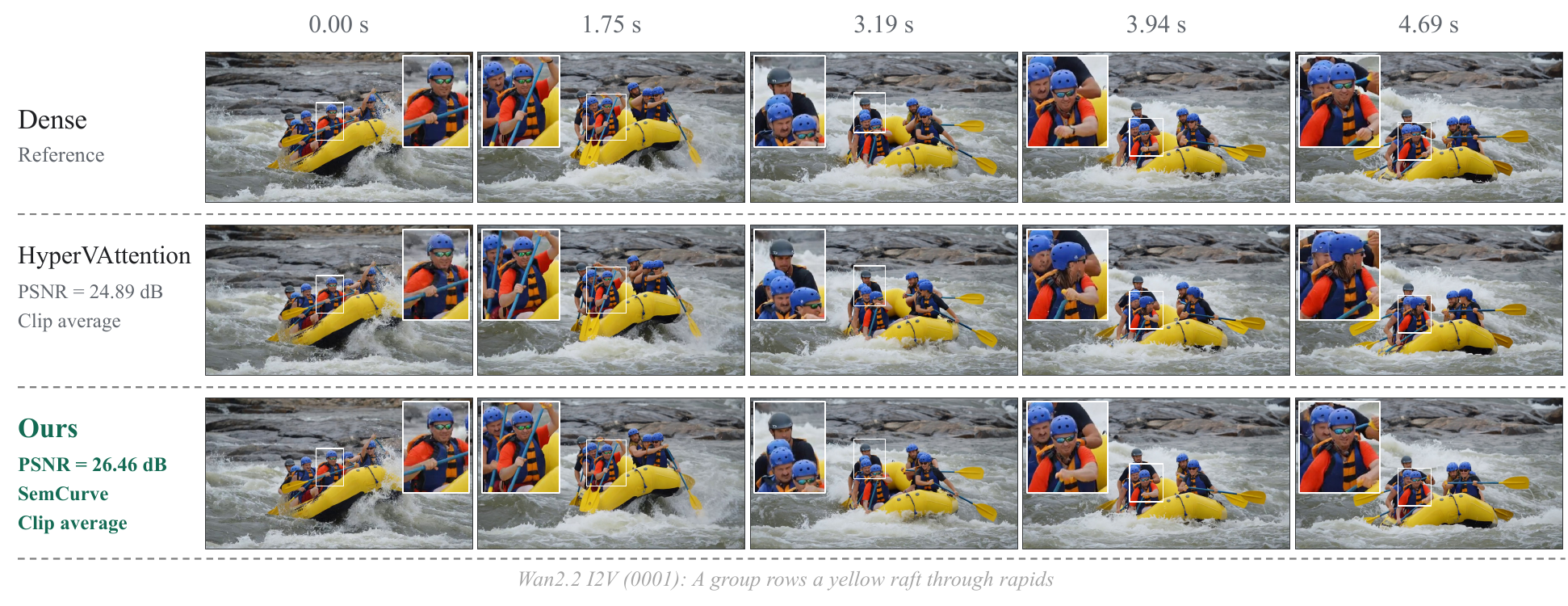}\\[2pt]
  \includegraphics[width=0.79\textwidth, trim=0 8 0 9, clip]{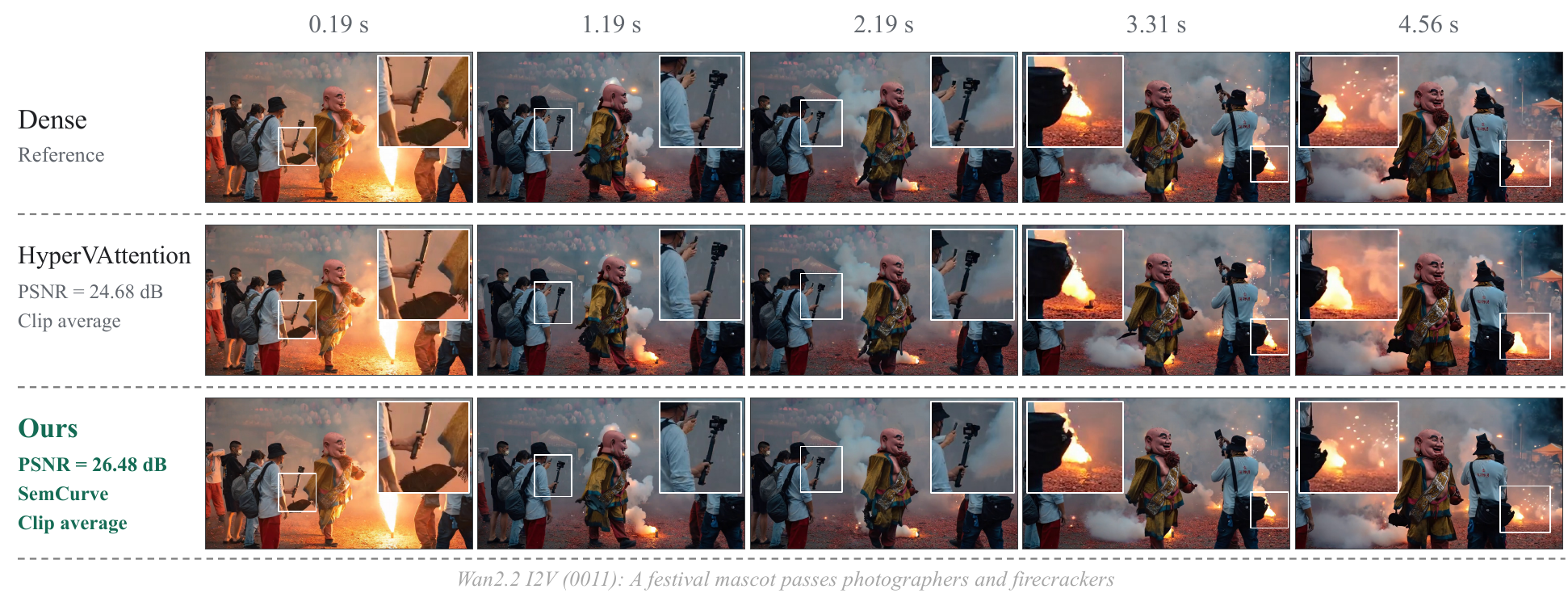}\\[2pt]
  \includegraphics[width=0.79\textwidth, trim=0 8 0 9, clip]{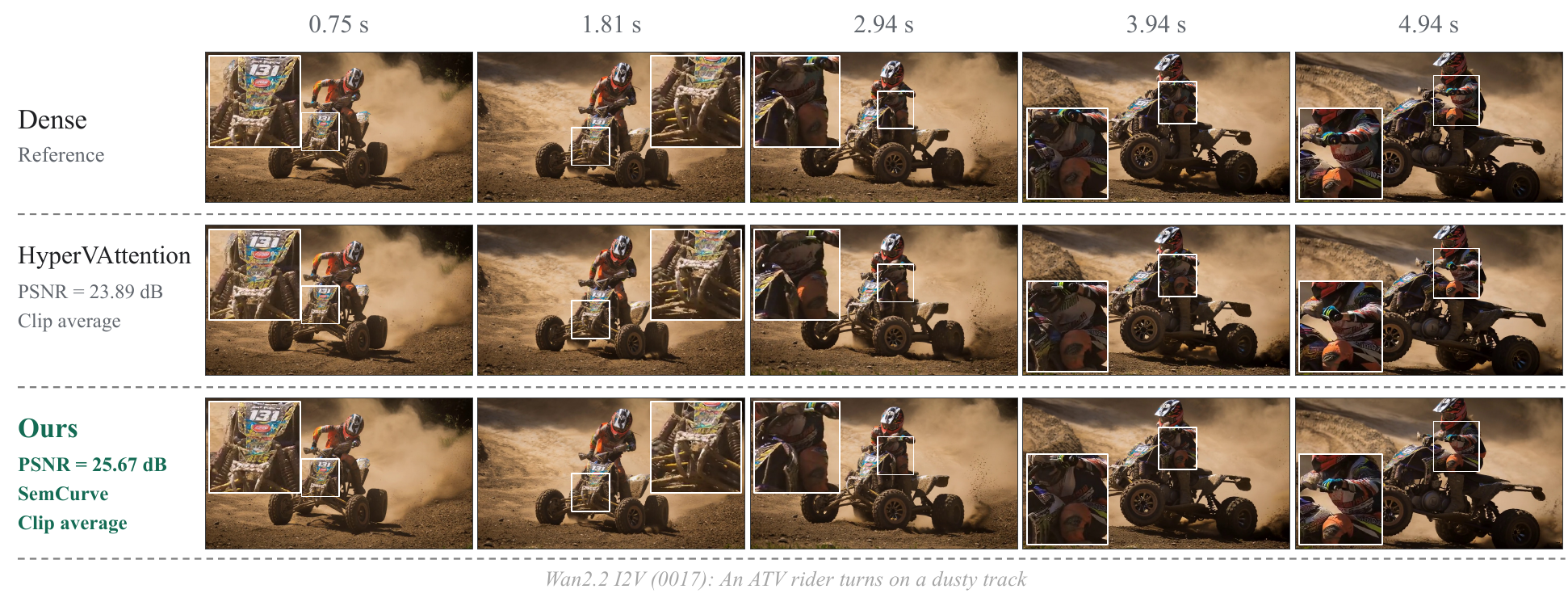}\\[2pt]
  \includegraphics[width=0.79\textwidth, trim=0 8 0 9, clip]{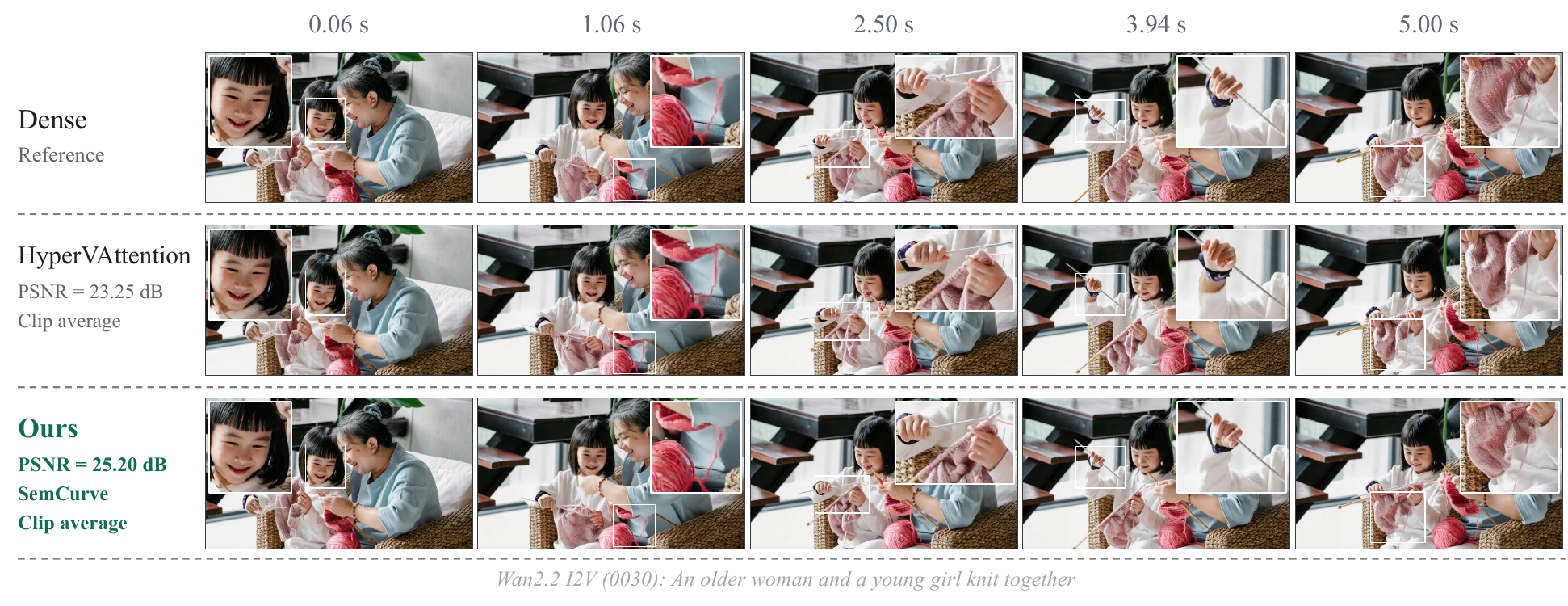}
  \caption{Dense attention, HVA~\cite{lee2026hypervattention} and \method on four Wan2.2 image-to-video prompts; PSNR covers each full clip.}
  \label{fig:qualitative_wan_i2v}
\end{figure*}

\subsection{Experimental setup and evaluation protocol}
\label{sec:exp_details}

\begin{table}[t]
  \centering
  \captionsetup{singlelinecheck=false}
  \caption{Paired ablation differences on 48 HunyuanVideo development prompts (mean $\pm$ s.e.).
    Parentheses: prompts favouring the first variant; $^*$difference of means.}
  \label{tab:abl_paired}
  \vspace{-3mm}
  \begingroup
  \footnotesize
  \setlength{\tabcolsep}{2.5pt}
  \renewcommand{\arraystretch}{1.02}
  \resizebox{\columnwidth}{!}{%
  \begin{tabular}{@{\hspace{4pt}}lcc@{\hspace{4pt}}}
    \toprule
    \textbf{Comparison} & \textcolor{HdrOverall}{$\boldsymbol{\Delta}$\textbf{PSNR (dB)} $\uparrow$} & \textcolor{HdrOverall}{$\boldsymbol{\Delta}$\textbf{SSIM} $\uparrow$} \\
    \specialrule{\lightrulewidth}{\aboverulesep}{0pt}
    \rowcolor{ClosedSourceBg}\multicolumn{3}{@{\hspace{4pt}}l}{\modelgroup{closedsourcecolor}{(a) Token order}} \\
    Raster order $-$ full             & $-7.14{\scriptstyle\pm0.42}$ (0/48)  & $-0.099{\scriptstyle\pm0.008}$ (2/48) \\
    Random cluster order $-$ full     & $-3.84{\scriptstyle\pm0.39}$ (2/48)  & $-0.055{\scriptstyle\pm0.008}$ (2/48) \\
    MST, no seriation $-$ full        & $-0.59{\scriptstyle\pm0.27}$ (17/48) & $-0.006{\scriptstyle\pm0.003}$ (15/48) \\
    Random cluster $-$ MST, no ser.   & $-3.25{\scriptstyle\pm0.37}$ (4/48)  & $-0.049{\scriptstyle\pm0.008}$ (4/48) \\
    \specialrule{\lightrulewidth}{\aboverulesep}{0pt}
    \rowcolor{OpenWeightBg}\multicolumn{3}{@{\hspace{4pt}}l}{\modelgroup{openweightcolor}{(b) Compensation and SVG-EAR bridge}} \\
    Top-$p$, no comp.\ $-$ comp.      & $-3.24{\scriptstyle\pm0.37}$ (7/48)  & $-0.041{\scriptstyle\pm0.006}$ (8/48) \\
    SVG-EAR $-$ full                  & $-1.89{\scriptstyle\pm0.40}$ (9/48)  & $-0.012{\scriptstyle\pm0.005}$ (9/48) \\
    Full, mean only $-$ full          & $-1.59{\scriptstyle\pm0.42}$ (11/48) & $-0.012{\scriptstyle\pm0.005}$ (12/48) \\
    \specialrule{\lightrulewidth}{\aboverulesep}{0pt}
    \rowcolor{ClosedSourceBg}\multicolumn{3}{@{\hspace{4pt}}l}{\modelgroup{closedsourcecolor}{(c) Routing budget}} \\
    EAR, floor $m_0$ $-$ top-$p$      & $-0.09{\scriptstyle\pm0.16}$ (24/48) & $-0.001{\scriptstyle\pm0.003}$ (26/48) \\
    EAR, floor $2m_0$ $-$ floor $m_0$ & $+1.89{\scriptstyle\pm0.42}$ (40/48) & $+0.027{\scriptstyle\pm0.006}$ (43/48) \\
    EAR, floor $2m_0$ $-$ top-$p$     & $+1.80{\scriptstyle\pm0.37}$ (40/48) & $+0.026^*$ \\
    \bottomrule
  \end{tabular}%
  }
  \endgroup
\end{table}

\noindent\textbf{Models and sampling.}
HunyuanVideo-T2V-13B~\cite{kong2024hunyuanvideo} comprises 20 dual-stream and 40 single-stream transformer blocks, which we run via Diffusers~\cite{vonplaten2022diffusers} in bf16.
Generating 129 frames at $720\times1280$ yields $33\times45\times80 = 118{,}800$ video tokens followed by the text tokens; we sample for 50 steps using the flow-matching~\cite{lipman2023flow} Euler sampler with shift $7.0$ and embedded guidance $6.0$.
Wan2.2-T2V/I2V-A14B~\cite{wan2025wan,wan2025wan22} alternates between a high-noise and a low-noise expert of 40 transformer blocks each, also run in Diffusers in bf16.
With 0-based step indexing, the high-noise expert runs on steps 0--20 (T2V) or 0--17 (I2V), and the low-noise expert starts at step 21 or 18.
Each expert maintains a separate sparse-attention instance in \method, SVG2 and SVG-EAR (whereas HVA shares one instance across both experts): the high-noise expert runs 50 $k$-means iterations from random seeds on dense queries and keys at step 0 followed by 1 iteration per remaining dense warm-up step (steps 1--9), while the low-noise expert runs 50 iterations from random seeds and builds its initial semantic curve at its first active step along the sparse trajectory.
On saved inputs at layers 5 and 25 across both passes, re-initialising the low-noise expert matches normal-operation relative attention error on the following step ($3.0$--$3.3\%$ on T2V and $4.6$--$5.6\%$ on I2V), whereas warm-starting with 1 iteration from high-noise centroids increases error by $6$--$21\%$ at the same density ($3.2$--$3.9\%$ and $4.9$--$6.2\%$) due to differing query and key geometry between experts.
End to end across the 50 test prompts, this switch step adds $30.5$\,s on T2V and $30.4$\,s on I2V ($0.9\%$ of DiT time) with CFG-coherent routing, and $60.8$\,s and $60.7$\,s ($1.7\%$) with independent routing.
We generate 81 frames at $720\times1280$, yielding $21\times45\times80 = 75{,}600$ video tokens.
Following HVA~\cite{lee2026hypervattention}, we sample for 50 steps with UniPC~\cite{zhao2023unipc} (shift $5.0$), Wan2.2's default negative prompt and classifier-free guidance~\cite{ho2022classifier} at scales $4/3$ for the T2V high-/low-noise experts and $5/5$ for I2V.
Self-attention is sparse except in the first layer and the first 10 steps ($20\%$; 5 steps in ablations).

\noindent\textbf{Shared protocol.}
All methods run inside a single attention-processor shell.
The QKV projection, QK-normalisation, RoPE, text concatenation and the dense FlashAttention-3 kernel during warm-up are identical across methods, isolating differences strictly to the sparse attention core.
For the baselines, the shell reproduces SVG2's $k$-means initialisation during the dense steps.
Each video is generated on a dedicated, otherwise idle NVIDIA H20 GPU.

\noindent\textbf{Prompts.}
For text-to-video generation, we use VBench's model-specific augmented prompts~\cite{huang2024vbench}\footnote{\href{https://github.com/Vchitect/VBench/tree/master/prompts/augmented_prompts}{\nolinkurl{https://github.com/Vchitect/VBench/tree/master/prompts/augmented_prompts}}}, which rewrite the same 946 line-aligned base prompts separately for HunyuanVideo and Wan, and sample 50 base prompts uniformly at random with a fixed seed; each model receives its own rewrite.
For image-to-video generation, we draw 50 image--prompt pairs from VBench-I2V~\cite{huang2025vbenchpp} (35 from subject and 15 from background dimensions), resize their 16:9 crops to $1280\times720$, and expand each caption once with Wan2.2's Qwen prompt extender, freezing the result so every method---including dense attention---receives identical text.
The development set used for tuning and ablations comprises the first 48 prompts of a fixed shuffled order of the HunyuanVideo list and is disjoint from the test set.
All methods share one random seed per prompt.

\noindent\textbf{Baselines.}
Clustering-based methods form our primary algorithmic comparison because they share feature-dependent grouping with \method; position-based methods are retained in the main results to span the broader fidelity--speed trade-off, with SpargeAttn remaining the fastest evaluated method.
We run the official implementations and operating points of all five baselines.
SVG2~\cite{yang2025svg2} uses 400 query clusters (300 on Wan2.2) and 1000 key clusters, top-$p$ threshold $0.9$, minimum key-cluster ratio $0.10$, and $k$-means with 50 initial iterations and 2 iterations per step; we invoke its attention core unmodified.
SVG-EAR~\cite{zhou2026svg} uses the same hyperparameters and replaces only the attention processor, which we mirror.
SpargeAttn~\cite{zhang2025spargeattn} uses top-$k$ $0.3$ (combining online block filtering with INT8/FP8 quantisation in its released raster-order code), Jenga~\cite{zhang2025jenga} uses its official base configuration with progressive-resolution generation disabled to isolate 720p self-attention, and HVA~\cite{lee2026hypervattention} uses its released scripts.
As a sanity check on our baseline setup, SVG-EAR improves over SVG2 by $+2.53$\,dB under our $20\%$ test warm-up and by $+2.24\pm0.27$\,dB (46 of 48 prompts) under our $10\%$ development warm-up on HunyuanVideo, matching its authors' reported gain.

\noindent\textbf{\method configurations.}
All runs use $C_q = 512$ query and $C_k = 1024$ key clusters, one $k$-means iteration per step, $B_q = 128$, $B_k = 64$, curve refresh interval $T_{\mathrm{ref}} = 5$ and variance-aware compensation.
Denoting threshold variants by \method-$\tau$, the default \method-0.7 uses error-aware routing at $\tau = 0.7$ with fill ratio $\rho = 0.10$, tuned solely on the 48 HunyuanVideo development prompts and transferred \emph{unchanged} to Wan2.2 (with CFG-coherent routing in the main results).
For trade-off sweeps, \method-0.5, \method-0.6 and \method-0.8 use $(\tau, \rho) = (0.5, 0.07)$, $(0.6, 0.08)$ and $(0.8, 0.10)$, respectively; on Wan2.2, these sweeps route each pass independently.
The ablations also include top-$p$ selection at $\tau = 0.8$ with $\rho = 0.10$ (\method-TopP).

\noindent\textbf{Metrics.}
PSNR, SSIM and LPIPS compare each method's video against the dense reference for the same prompt and seed.
\Cref{tab:ablation}a--c uses SVG2's evaluation code (VGG LPIPS), whereas \cref{tab:main} and \cref{tab:ablation}d use HVA's evaluation code (AlexNet LPIPS) for direct comparability with HVA's benchmark.
Evaluating the main results with VGG LPIPS preserves all method rankings: \method attains $0.108$, $0.179$ and $0.153$ \vs $0.119$, $0.177$ and $0.206$ for SVG-EAR and $0.136$, $0.181$ and $0.172$ for HVA.
Each metric is averaged over frames and then over prompts.
Because per-prompt PSNR differences vary substantially across prompts (standard deviation $1.0$--$1.7$\,dB against SVG-EAR and HVA, and up to $2.9$\,dB in ablations), small prompt subsets cannot resolve sub-dB gaps.
We therefore report paired differences as mean $\pm$ standard error over prompts (\cref{tab:abl_paired}), alongside win counts; these standard errors capture variation across prompts at a fixed seed.

For text-to-video, VBench evaluates the five dimensions reported by SVG2: subject consistency, background consistency, motion smoothness, aesthetic quality and imaging quality.
For image-to-video, it follows VBench-I2V across nine dimensions---I2V subject, I2V background, subject consistency, background consistency, motion smoothness, dynamic degree, aesthetic quality, imaging quality and temporal flickering---each averaged over its applicable prompts; we report the unweighted mean across dimensions in percent.
Mean dense DiT times are approximately $4{,}425$\,s on HunyuanVideo and $4{,}907$/$4{,}910$\,s on Wan2.2 T2V/I2V.
DiT time covers the denoising loop excluding VAE decoding; speedup is the per-prompt ratio of dense to sparse DiT time averaged over prompts (s.d.\ $0.008$--$0.019\times$, s.e.\ $\le 0.003\times$ across the 50 test prompts).
Density is the fraction of query--key pairs evaluated exactly over sparse self-attention calls only (excluding dense warm-up steps and the first layer).
For \method, density is logged on every sparse call across all 50 prompts, including text queries and always-attended text pages on HunyuanVideo (Wan2.2 self-attention operates on video tokens only, as text enters through cross-attention).
Baseline densities follow their released loggers: HVA records unpadded cluster-pair token fractions per run (tile-padded $128\times96$ CTA densities: $34.8\%$ HunyuanVideo, $46.4\%$ Wan2.2 T2V, $41.3\%$ Wan2.2 I2V); SpargeAttn and Jenga report selected fractions of $64\times128$ and $128\times128$ blocks across runs; and SVG2 and SVG-EAR use SVG2's logger on saved dense-trajectory inputs (3 steps $\times$ 6 layers, one prompt; video clusters only).

\noindent\textbf{Protocol differences.}
Our $20\%$ test warm-up (first 10 steps plus the first layer; 5 steps / $10\%$ in development ablations) matches HVA across all tasks and SVG-EAR on Wan2.2.
By contrast, SVG2's HunyuanVideo tables report $0\%$ and $30\%$ warm-up, SVG-EAR uses $30\%$ on HunyuanVideo (which increases fidelity at lower speed), and our GPU differs from theirs.
Absolute figures therefore cannot be compared directly with those published tables, whereas all comparisons in our paper follow the shared protocol above.

\subsection{CFG-coherent routing analysis}
\label{sec:cfg}

\begin{table*}[t]
  \centering
  \captionsetup{singlelinecheck=false}
  \caption{Guided attention error $e_{\mathrm{CFG}}$ (density in parentheses) on saved Wan2.2 inputs from one prompt.
    Indep.: per-pass routing; CFG-coh.: CFG-coherent routing; $\tau = 0.7$ unless noted.
    \textbf{Bold}: lowest error per row.}
  \label{tab:cfg}
  \vspace{-3mm}
  \begingroup
  \footnotesize
  \setlength{\tabcolsep}{4pt}
  \renewcommand{\arraystretch}{1.02}
  \begin{tabular*}{\textwidth}{@{\hspace{4pt}\extracolsep{\fill}}lccccccc@{\hspace{4pt}}}
    \toprule
    \textbf{Expert} & \textcolor{HdrOverall}{$\boldsymbol{g}$} & \textcolor{HdrOverall}{\textbf{Layer}} & \multicolumn{5}{c}{\textcolor{HdrQuality}{\textbf{Guided attention error} $\boldsymbol{e_{\mathrm{CFG}}}\!\downarrow$}} \\
    \cmidrule(lr){4-8}
    & & & \textbf{Indep.} & \textbf{Indep.}, $\boldsymbol{\tau = 0.8}$ & \textbf{SVG-EAR} & \textbf{HVA} & \textbf{CFG-coh.} \\
    \specialrule{\lightrulewidth}{\aboverulesep}{0pt}
    \rowcolor{OpenWeightBg}\multicolumn{8}{@{\hspace{4pt}}l}{\modelgroup{openweightcolor}{Text-to-video}} \\
    \multirow{2}{*}{High-noise} & \multirow{2}{*}{4} & 5  & 0.091 (26\%) & 0.085 (31\%) & 0.070 (41\%) & 0.061 (49\%) & \bestscore{0.034} (28\%) \\
                               &                    & 25 & 0.091 (22\%) & \bestscore{0.086} (25\%) & 0.092 (33\%) & 0.157 (44\%) & 0.092 (25\%) \\
    \specialrule{\lightrulewidth}{1pt}{1pt}
    \multirow{2}{*}{Low-noise}  & \multirow{2}{*}{3} & 5  & 0.080 (24\%) & 0.075 (28\%) & 0.071 (35\%) & 0.051 (44\%) & \bestscore{0.030} (25\%) \\
                               &                    & 25 & 0.071 (21\%) & 0.069 (23\%) & 0.075 (28\%) & 0.098 (38\%) & \bestscore{0.055} (23\%) \\
    \specialrule{\lightrulewidth}{\aboverulesep}{0pt}
    \rowcolor{OpenWeightBg}\multicolumn{8}{@{\hspace{4pt}}l}{\modelgroup{openweightcolor}{Image-to-video}} \\
    \multirow{2}{*}{High-noise} & \multirow{2}{*}{5} & 5  & 0.181 (26\%) & 0.172 (31\%) & 0.188 (40\%) & 0.069 (47\%) & \bestscore{0.051} (28\%) \\
                               &                    & 25 & 0.112 (21\%) & 0.108 (23\%) & 0.115 (30\%) & 0.149 (37\%) & \bestscore{0.086} (24\%) \\
    \specialrule{\lightrulewidth}{1pt}{1pt}
    \multirow{2}{*}{Low-noise}  & \multirow{2}{*}{5} & 5  & 0.171 (24\%) & 0.164 (29\%) & 0.174 (38\%) & 0.102 (45\%) & \bestscore{0.052} (26\%) \\
                               &                    & 25 & 0.114 (20\%) & 0.112 (21\%) & 0.135 (22\%) & 0.133 (29\%) & \bestscore{0.072} (23\%) \\
    \bottomrule
  \end{tabular*}
  \endgroup
\end{table*}

We detail the CFG-coherent routing protocol, per-expert and per-layer errors (\cref{tab:cfg}), batched execution, and partial-sharing ablations on saved inputs.

\noindent\textbf{Batched pass execution and baseline wiring.}
Diffusers runs Wan2.2's conditional and unconditional passes as two sequential transformer calls ($g = 4$ and $3$ for the high- and low-noise experts on text-to-video; $g = 5$ for both on image-to-video).
For CFG-coherent routing, we batch both passes into a single call of batch size $2$ so that each attention call receives $\mathbf{Q}$ and $\mathbf{K}$ from both passes simultaneously, constructs one curve pair from $\frac{1}{2}(\mathbf{Q}^{\mathrm{cond}} + \mathbf{Q}^{\mathrm{unc}})$ and $\frac{1}{2}(\mathbf{K}^{\mathrm{cond}} + \mathbf{K}^{\mathrm{unc}})$, executes $\mathcal{S}^{\mathrm{cond}}_b \cup \mathcal{S}^{\mathrm{unc}}_b$, and computes exact attention and compensation using each pass's own features and page statistics.
Batching leaves dense outputs unchanged: on one text-to-video and one image-to-video prompt, batched dense videos are frame-identical to sequential ones (linear layers run per sample) and take $\approx 1\%$ longer; all reported speedups are measured against the sequential dense reference.
Clustering and building the curve once per call rather than once per pass reduces their combined cost on text-to-video from $6.0$\,s to $3.6$\,s per sparse step, including $0.65$\,s for pass averaging.
In all runs, HVA~\cite{lee2026hypervattention} shares its conditional clustering and attention map across passes via its released wiring, whereas SVG-EAR~\cite{zhou2026svg} runs its official per-pass cluster processor unmodified.
Unlike fixed $128\times64$ pages, where the union is an elementwise bitmask OR without padding, independently constructed cluster partitions cannot be unioned directly when their boundaries differ; a shared partition would allow unioning cluster-pair selections, though our evaluated variable-block implementations still retain FlashInfer planning and $128\times96$ tile padding.

\noindent\textbf{Saved-input protocol and per-layer errors.}
For perturbations of equal norm $e$ and cosine similarity $\gamma$, the CFG amplification factor $\sqrt{g^2+(g-1)^2-2g(g-1)\gamma}$ reaches $3.1\times$ at $g=3,\gamma=0.3$ and $5.7\times$ at $g=5,\gamma=0.2$, compared with $1.3\times$ and $1.7\times$ at $\gamma=0.95$.
\Cref{tab:cfg} decomposes the task-averaged guided errors $e_{\mathrm{CFG}}$ across experts and depths (task means: $0.077$/$0.153$ for SVG-EAR and $0.092$/$0.113$ for HVA on T2V/I2V).
We save the post-RoPE queries, keys and values of both passes along the dense trajectory of one prompt, under the main-experiment sampler, at layers 5 and 25 around the expert switch: step 20 (high-noise) and steps 21--22 (low-noise) for text-to-video, and step 17 and steps 18--19 for image-to-video.
For the low-noise expert, the first step warms up each method's state and the second is measured; for the high-noise expert, each method initialises from scratch on the snapshot (50 $k$-means iterations for \method and SVG-EAR, 10 for HVA as in its released configuration) to avoid multi-step tracking drift on an isolated step.
Each entry reports the relative $\ell_2$ error, against dense attention, of $\mathbf{o}^{\mathrm{unc}} + g\,(\mathbf{o}^{\mathrm{cond}} - \mathbf{o}^{\mathrm{unc}})$---a local single-prompt diagnostic at the attention layer that complements our 50-prompt end-to-end results.

Across the 8 cases, CFG-coherent routing attains the lowest guided error in 7 cases ($1.3$--$3.5\times$ below independent routing at $+1$--$3$ percentage points of density) and ties independent routing in the eighth (high-noise T2V at layer 25: $0.092$ \vs $0.091$, and $0.086$ at $\tau = 0.8$).
Despite having the largest single-pass errors ($0.051$--$0.124$ \vs $0.032$--$0.063$ for SVG-EAR and $0.029$--$0.057$ for independent \method), HVA's high inter-pass correlation ($\gamma$ up to $0.96$ \vs $0.17$--$0.34$ for independent \method) cancels most of its amplified error mismatch at layer 5, outperforming SVG-EAR and independent \method in all four shallow cases before degrading at layer 25 (up to $0.157$ on T2V and $0.149$ on I2V) where the two passes diverge.
Under independent routing, raising $\tau$ to $0.8$ cuts per-pass error by $5$--$8\%$ but guided error by only $2$--$7\%$, as the uncorrelated component dominates.

\noindent\textbf{Ablation of partial-sharing variants.}
On the same snapshots, we evaluate five sharing levels under \method-0.7's hyperparameters to isolate which shared components are necessary:
\begin{enumerate}[label=(\roman*)]
  \item \emph{HVA-style full conditional reuse} (the unconditional pass reuses conditional clustering, permutations and page tables; compatible with sequential passes) cuts guided error by $2.5$--$3.3\times$ at layer 5, but at layer 25---where conditional and unconditional features diverge---it inflates unconditional per-pass error by $1.5$--$2.3\times$, leaving guided error slightly below independent routing on low-noise experts yet substantially worse on high-noise experts ($0.136$ \vs $0.091$ on T2V).
  \item \emph{Conditional centroids and curve only} (each pass reassigns its own cluster labels) barely raises inter-pass correlation ($\gamma = 0.22$--$0.48$).
  \item \emph{Shared conditional permutations, separate routing} falls between independent routing and full conditional reuse.
  \item \emph{Pass-averaged permutations, separate routing} matches (iii) at layer 5 and improves layer 25 by removing conditional-only bias.
  \item \emph{Pass-averaged permutations + union selection} (CFG-coherent routing) is best or tied across all 8 expert--layer cases.
\end{enumerate}

\subsection{Ablation studies and sensitivity analysis}
\label{sec:abl_details}

\begin{table}[t]
  \centering
  \captionsetup{singlelinecheck=false}
  \caption{Sensitivity on 18 saved HunyuanVideo snapshots, changing one setting of \method-0.7 at a time.
    Error: relative $\ell_2$ attention error against dense attention; ms: one call on an H20.}
  \label{tab:sens}
  \vspace{-3mm}
  \begingroup
  \footnotesize
  \setlength{\tabcolsep}{3.5pt}
  \renewcommand{\arraystretch}{1.02}
  \begin{tabular*}{\columnwidth}{@{\hspace{4pt}\extracolsep{\fill}}lcccc@{\hspace{4pt}}}
    \toprule
    \textbf{Setting} & \multicolumn{2}{c}{\textcolor{HdrQuality}{\textbf{Quality}}} & \multicolumn{2}{c}{\textcolor{HdrEfficiency}{\textbf{Efficiency}}} \\
    \cmidrule(lr){2-3} \cmidrule(lr){4-5}
    & \textbf{Mean err.} & \textbf{p99 err.} & \textbf{Dens.} & \textbf{ms} \\
    \specialrule{\lightrulewidth}{\aboverulesep}{0pt}
    \rowcolor{ClosedSourceBg}\multicolumn{5}{@{\hspace{4pt}}l}{\modelgroup{closedsourcecolor}{Baseline and default}} \\
    SVG-EAR~\cite{zhou2026svg}    & 0.0274 & 0.190 & 26.2\% & 470 \\
    \textbf{Default} (\method-0.7) & 0.0190 & 0.103 & 24.7\% & 434 \\
    \specialrule{\lightrulewidth}{\aboverulesep}{0pt}
    \rowcolor{OpenWeightBg}\multicolumn{5}{@{\hspace{4pt}}l}{\modelgroup{openweightcolor}{Block and page sizes}} \\
    $B_q = 64$                    & 0.0180 & 0.093 & 24.7\% & 776 \\
    $B_q = 256$                   & 0.0214 & 0.136 & 24.8\% & 428 \\
    $B_k = 32$                    & 0.0174 & 0.093 & 24.7\% & 477 \\
    $B_k = 128$                   & 0.0215 & 0.120 & 24.8\% & 419 \\
    \specialrule{\lightrulewidth}{\aboverulesep}{0pt}
    \rowcolor{ClosedSourceBg}\multicolumn{5}{@{\hspace{4pt}}l}{\modelgroup{closedsourcecolor}{Cluster counts}} \\
    $C_q / C_k = 256 / 512$       & 0.0218 & 0.132 & 24.9\% & 426 \\
    $C_q / C_k = 1024 / 2048$     & 0.0191 & 0.106 & 24.7\% & 452 \\
    \specialrule{\lightrulewidth}{\aboverulesep}{0pt}
    \rowcolor{OpenWeightBg}\multicolumn{5}{@{\hspace{4pt}}l}{\modelgroup{openweightcolor}{Variance scale}} \\
    Variance scale 0              & 0.0251 & 0.138 & 24.7\% & 434 \\
    Variance scale 0.5            & 0.0214 & 0.115 & 24.7\% & 434 \\
    Variance scale 2              & 0.0386 & 0.205 & 24.7\% & 434 \\
    \bottomrule
  \end{tabular*}
  \endgroup
\end{table}

\noindent\textbf{End-to-end ablations.}
The single-pass ablations in \cref{tab:ablation}a--c run on the 48-prompt development set under the shared protocol above, except that only the first 5 of 50 steps and the first layer are dense (whereas the CFG ablation uses the 50-prompt Wan2.2 test protocol and the saved inputs in \cref{sec:cfg}).
Each variant modifies one component of \method-0.7 ($\tau = 0.7$, $\rho = 0.10$, error-aware routing, compensation) or of \method-TopP ($\tau = 0.8$, $\rho = 0.10$, top-$p$ selection, compensation) while holding all else fixed.
For token ordering, \emph{raster order} skips $k$-means and slices blocks and pages from the native $(t, h, w)$ order; \emph{random cluster order} keeps tokens within each cluster contiguous but draws a fresh random cluster order at every curve refresh without seriation; and \emph{MST, no seriation} retains the MST order while leaving tokens within each cluster in index order.
For compensation, \emph{SVG-EAR} runs the official SVG-EAR processor under the same 5-dense-step protocol (\method-0.7 improves over it by $+1.89\pm0.40$\,dB and $+0.012\pm0.005$ SSIM, each on 39 of 48 prompts), while \emph{Full, mean only} zeroes the variance term in both compensation and routing.
For the routing budget, \emph{floor $m_0$} replaces $\max(m^{\tau}_b, 2m_0)$ with $\max(m^{\tau}_b, m_0)$ at $\tau = 0.8$ and $\rho = 0.10$, matching the density of top-$p$ selection, whereas the floor-$2m_0$ row is \method-0.6 ($\tau = 0.6$, $\rho = 0.08$) at nearly the same density.
Variant runs compile the sparse kernels once per process before the first video, excluding one-time Triton autotuning from their timing (unlike the reference runs); this affects DiT time on a few prompts but not the generated videos.
We did not evaluate cluster-aligned pages, pre-RoPE clustering or Hilbert curves combined with our compensation and EAR end to end.

\noindent\textbf{Sensitivity on saved inputs.}
We save the post-RoPE queries, keys and values (video and text) from a dense HunyuanVideo run on one prompt at 0-based steps 6, 15 and 30 and transformer layers 1, 10, 19, 25, 40 and 55 (of 60 blocks, where layer 0 is always dense; step 6 serves here as a dense-trajectory snapshot rather than a sparse-run state), yielding 18 snapshots.
Starting from \method-0.7, we vary one hyperparameter at a time (\cref{tab:sens}).
For each setting and snapshot, three calls warm-start $k$-means and one subsequent call is timed on an otherwise idle GPU.
We report the mean and 99th-percentile per-token relative $\ell_2$ attention error against dense attention (over both video and text queries), averaged across snapshots.
For the curve refresh study (\cref{tab:refresh}), we save 11 consecutive steps (10--20) from another development prompt at layers 10 and 40 and replay them sequentially, carrying \method's state across steps as in a full run while recomputing the MST every $T_{\mathrm{ref}}$ steps.

\noindent\textbf{Decoupled granularity and MST refresh.}
The default block sizes ($B_q / B_k = 128 / 64$) and cluster counts ($C_q / C_k = 512 / 1024$) sit at the knee of the error--time trade-off (\cref{tab:sens}).
Halving $B_q$ reduces mean attention error by $5\%$ at $79\%$ higher runtime, while halving $B_k$ reduces it by $8\%$ at $10\%$ higher runtime.
Conversely, doubling either size or halving the cluster counts inflates the 99th-percentile error by $17$--$32\%$, and doubling the cluster counts yields no gain at $4\%$ higher runtime.
Notably, even at $B_k = 128$ ($0.0215$ mean error, $0.120$ p99), \method still outperforms SVG-EAR ($0.0274$ mean, $0.190$ p99, $\approx 119$ keys per cluster), confirming that our improvement does not stem solely from smaller pages.
Scaling the variance term by $0$ or $0.5$ increases mean error by $32\%$ and $13\%$, while scaling it by $2$ doubles it: the analytic variance coefficient performs best among tested scales, and over-correcting is more damaging than omitting the term.
Refreshing the MST every $T_{\mathrm{ref}} = 5$ steps instead of every step leaves snapshot error virtually unchanged (at fixed density $20.2\%$ in layer 10 and $20.5\%$ in layer 40) while cutting curve time by $3.6$--$4.2\times$---less than $5\times$ because within-cluster seriation projections and sorting still execute every step.
Although $T_{\mathrm{ref}} = 10$ saves a further third of curve time at the same snapshot error, we keep $T_{\mathrm{ref}} = 5$ as a conservative default without end-to-end tuning at $T_{\mathrm{ref}} = 10$.

\subsection{Qualitative and perceptual results}
\label{sec:qualitative}

\begin{figure}[t]
  \centering
  \includegraphics[width=\columnwidth]{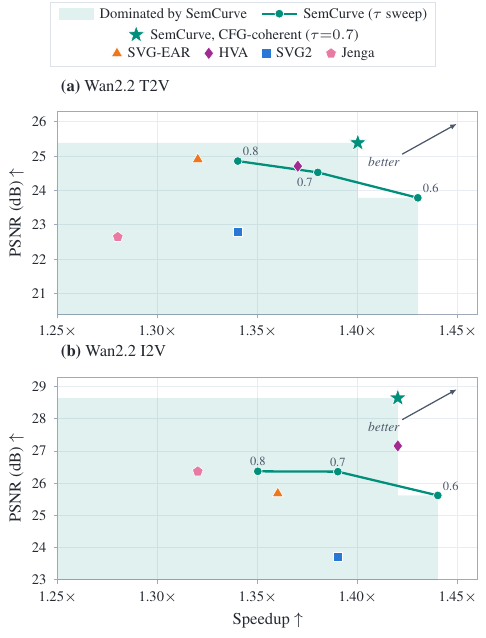}
  \caption{PSNR--speed trade-off on Wan2.2 text-to-video (a) and image-to-video (b).
    Labels denote $\tau$ for the independent-routing sweep, stars mark CFG-coherent routing ($\tau = 0.7$), and baselines use official operating points.}
  \label{fig:tradeoff_wan}
\end{figure}

\noindent\textbf{More examples.}
\Cref{fig:qualitative_more} compares dense attention, HVA and \method on four HunyuanVideo prompts; \method achieves higher PSNR on all four ($37.96$, $35.18$, $34.42$ and $35.08$\,dB \vs $32.41$, $29.55$, $30.32$ and $27.99$\,dB).
HVA redraws the printed graphic on the frisbee, alters the rider and motorcycle at $5.29$\,s, and introduces a hand in front of the parked car at $3.33$\,s that is absent in the dense reference.
On the jogger (bottom), HVA runs at nearly the same speedup ($1.67\times$ \vs $1.68\times$) despite higher density ($31.0\%$ \vs $23.3\%$).
In the dense video, the red soles of the jogger's shoes face the camera whenever a heel lifts; \method preserves both the red soles and the stride phase, whereas HVA loses the red soles at $0.42$\,s and $1.67$\,s, places both feet on the belt at $1.67$\,s where the dense video lifts a heel, and shifts the raised foot at $2.67$\,s.

\noindent\textbf{What changes, and how often.}
In the jogger clip, both methods preserve the static background while differences concentrate on the feet, where HVA alters motion content rather than merely blurring textures: the stride drifts out of phase in \cref{fig:qualitative_more}.
Such edits remain visually plausible yet diverge from the dense reference, which PSNR captures ($27.99$\,dB for HVA \vs $35.08$\,dB for \method).
A likely factor is compensation: HVA omits compensation and therefore drops the attention mass of every unselected cluster pair, whereas removing compensation from \method-TopP costs $3.24$\,dB in our ablations.
Although the jogger clip was selected to make differences clearly visible---its $7.1$\,dB PSNR gap exceeds the $3.38$\,dB test-set mean on HunyuanVideo---the direction is systematic: \method beats HVA in PSNR on all 50 test prompts ($+3.38 \pm 0.23$\,dB).

\noindent\textbf{Wan2.2 text-to-video.}
\Cref{fig:qualitative_wan_t2v} compares dense attention, HVA and \method on four Wan2.2 text-to-video prompts (81 frames at 720p).
HVA is the fastest clustering baseline ($1.37\times$ \vs $1.40\times$; SVG-EAR is $0.20$\,dB higher in mean PSNR at $1.32\times$) and is retained as a consistent comparator across all qualitative figures, with examples chosen to illustrate detail differences.
From top to bottom (a ballroom scene, a shark by a coral reef, a sports car at a traffic light and a porcelain bowl beside a lace curtain), \method achieves $22.67$, $23.95$, $24.57$ and $25.18$\,dB PSNR, compared with $20.88$, $22.48$, $22.91$ and $23.31$\,dB for HVA.

\noindent\textbf{Wan2.2 image-to-video.}
\Cref{fig:qualitative_wan_i2v} shows four Wan2.2 image-to-video comparisons against HVA (the strongest baseline on I2V, likewise chosen to highlight visible differences).
From top to bottom (rafting through rapids, a festival mascot passing photographers and firecrackers, an ATV rider on a dusty track, and a woman and a girl knitting together), \method reaches $26.46$, $26.48$, $25.67$ and $25.20$\,dB PSNR, against $24.89$, $24.68$, $23.89$ and $23.25$\,dB for HVA.

\noindent\textbf{Perceptual scores.}
VBench evaluates visual plausibility rather than dense-output fidelity, and all ranked methods lie within $0.4$ points of dense attention, offering little separation.
Fidelity to the dense video is therefore our primary criterion, with VBench serving as a plausibility check (without a human study, we make no claim of perceptual superiority).
Comparing each method to the dense reference per video---averaging across VBench dimensions excluding the binary dynamic degree---every evaluated method stays within $0.2$ points of dense attention on text-to-video for both models.
Image-to-video is the exception, reflecting the guidance effect analysed in \cref{sec:cfg}: with independent routing, \method-0.7 scores $0.50$ points below dense (higher on only 3 of 50 prompts) and SVG-EAR scores $0.28$ points below (7 of 50), whereas HVA, which shares its map across passes, lies $0.12$ points below.
These drops concentrate in input-image consistency, temporal consistency and aesthetics: I2V subject consistency falls from $98.21$ to $97.12$, and subject consistency, background consistency and aesthetic quality each drop by about $0.9$ points.
CFG-coherent routing recovers these losses, finishing $0.07$ points below dense overall with $98.15$ I2V subject consistency, confirming the fidelity gains on VBench.

\subsection{Efficiency and quality--speed trade-offs}
\label{sec:efficiency_more}

\noindent\textbf{Quality--speed trade-off on Wan2.2.}
On HunyuanVideo (where baselines are plotted at their official operating points without sweeping), intermediate \method-0.6 reaches $36.08$\,dB ($+0.94\pm0.25$\,dB over SVG-EAR on 33 of 50 prompts) at $1.79\times$.
\Cref{fig:tradeoff_wan} extends \cref{fig:tradeoff} to Wan2.2.
Under independent routing, sweeping $\tau$ does not surpass the strongest baselines.
On text-to-video, \method-0.8 ties SVG-EAR in PSNR ($24.86$ \vs $24.91$\,dB; paired difference $-0.05\pm0.14$\,dB) at slightly higher speed ($1.34\times$ \vs $1.32\times$), while \method-0.7 trails by $0.38$\,dB at $1.38\times$.
On image-to-video, \method-0.7 and \method-0.8 exceed SVG-EAR by roughly $0.7$\,dB yet remain $0.8$\,dB below HVA, and the sweep saturates: raising $\tau$ from $0.7$ to $0.8$ adds only $0.01$\,dB at $3\%$ lower speed.
Increasing density within the tested range does not close this gap, consistent with our saved-input diagnostic indicating that weakly correlated pass errors drive saturation.
CFG-coherent routing shifts \method off this curve rather than along it: at a speedup between $\tau = 0.7$ and $\tau = 0.6$, it gains $0.86$\,dB on text-to-video and $2.30$\,dB on image-to-video over \method-0.7, exceeding every shown baseline in PSNR at equal or higher speedup, including HVA on image-to-video ($+1.49$\,dB at the same $1.42\times$).
Jenga is competitive on image-to-video ($26.37$\,dB at $1.32\times$) but trails \method by $2.3$\,dB.

\begin{figure}[t]
  \centering
  \includegraphics{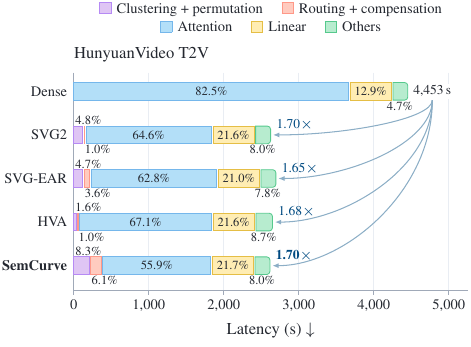}
  \caption{Latency breakdown for one HunyuanVideo prompt (\method-0.7); speedups are relative to dense attention.}
  \label{fig:latency_hunyuan}
\end{figure}

\noindent\textbf{Measurement.}
For \cref{fig:latency,fig:latency_hunyuan,tab:overhead}, each stage is timed with CUDA events on the compute stream and read out at the synchronisation already performed for DiT timing, adding no host synchronisation.
Nested intervals are charged their exclusive time, and Others absorbs the remaining forward time.
For SVG2, SVG-EAR and HVA, stage boundaries come from their official internal timers redirected to these events.
Instrumented DiT times remain within $0.8\%$ of uninstrumented runs on the same prompt for every method; these single-prompt profiles explain component costs rather than cross-prompt variance.

\noindent\textbf{Latency breakdown on HunyuanVideo.}
\Cref{fig:latency_hunyuan} repeats \cref{fig:latency} for the first HunyuanVideo test prompt.
Attention accounts for $82.5\%$ of dense DiT time here, versus $67.8\%$ on Wan2.2, because the longer sequence and narrower hidden dimension raise attention's share of FLOPs; every sparse method therefore achieves a larger speedup, and the zero-cost sparse-attention ceiling rises from $2.10\times$ to $2.85\times$.
Among clustering-based methods, \method spends the least time in the attention kernel ($1{,}461$\,s \vs $1{,}694$--$1{,}776$\,s, mirroring Wan2.2 at $1{,}440$\,s \vs $1{,}839$--$1{,}997$\,s) and the most in overhead ($377$\,s, or $14.4\%$ of the run, \vs $70$--$223$\,s).
At $\tau = 0.7$, these two effects nearly offset: \method matches SVG2 in speed ($1.70\times$) and outpaces HVA and SVG-EAR on this prompt, while computing fewer query--key pairs and exceeding them by $1.76$--$4.29$\,dB on average.

\begin{table}[t]
  \centering
  \captionsetup{singlelinecheck=false}
  \caption{Attention-path time per sparse step (s) on one prompt (Wan2.2: both passes).
    SC: \method; Attn.: kernel; Route: selection, page tables and FlashInfer planning (SVG2/SVG-EAR/HVA); Total: all stages; Ratio: $\text{Attn.}/(\text{Dense}\cdot\text{Dens.})$.
    \textbf{Bold}: lowest cluster-based total.}
  \label{tab:overhead}
  \vspace{-3mm}
  \begingroup
  \footnotesize
  \setlength{\tabcolsep}{1.05pt}
  \renewcommand{\arraystretch}{1.02}
  \resizebox{\columnwidth}{!}{%
  \begin{tabular}{@{\hspace{1pt}}lccccccccc@{\hspace{1pt}}}
    \toprule
    \textbf{Method} & \textcolor{HdrEfficiency}{\textbf{Dens.}} & \multicolumn{6}{c}{\textcolor{HdrEfficiency}{\textbf{Time per stage (s)}}} & \multicolumn{2}{c}{\textcolor{HdrOverall}{\textbf{Overall}}} \\
    \cmidrule(lr){3-8} \cmidrule(lr){9-10}
    & & \textbf{Attn.} & \textbf{Clust.} & \textbf{Curve} & \textbf{Perm.} & \textbf{Route} & \textbf{Comp.} & \textbf{Total} & \textbf{Ratio} \\
    \specialrule{\lightrulewidth}{\aboverulesep}{0pt}
    \rowcolor{OpenWeightBg}\multicolumn{10}{@{\hspace{4pt}}l}{\modelgroup{openweightcolor}{Wan2.2 T2V}} \\
    SpargeAttn     & 30\% & 10.08 & --   & --   & --   & 0.78 & --   & 11.13 & 0.54 \\
    Jenga          & 44\% & 38.78 & --   & --   & 1.07 & 0.41 & --   & 40.26 & 1.37 \\
    \specialrule{\lightrulewidth}{1pt}{1pt}
    SVG2           & 34\% & 27.46 & 3.21 & --   & 0.24 & 0.61 & --   & 31.52 & 1.25 \\
    SVG-EAR        & 34\% & 27.01 & 3.21 & --   & 0.24 & 1.15 & 1.89 & 33.50 & 1.25 \\
    HVA            & 43\% & 30.82 & 0.64 & --   & 0.22 & 0.75 & --   & 32.43 & 1.11 \\
    SC-0.7         & 25\% & 16.22 & 3.75 & 2.23 & 1.75 & 2.29 & 2.48 & 28.72 & 1.02 \\
    CFG-coh.       & 26\% & 17.01 & 2.53 & 1.08 & 1.40 & 2.28 & 2.49 & \bestscore{26.80} & 1.02 \\
    \specialrule{\lightrulewidth}{\aboverulesep}{0pt}
    \rowcolor{ClosedSourceBg}\multicolumn{10}{@{\hspace{4pt}}l}{\modelgroup{closedsourcecolor}{HunyuanVideo T2V}} \\
    SpargeAttn     & 30\% & 11.20 & --   & --   & --   & 0.70 & --   & 12.09 & 0.52 \\
    Jenga          & 20\% & 19.65 & --   & --   & 0.77 & 0.21 & --   & 20.63 & 1.39 \\
    \specialrule{\lightrulewidth}{1pt}{1pt}
    SVG2           & 26\% & 22.98 & 1.51 & --   & 0.44 & 0.63 & --   & 25.56 & 1.22 \\
    SVG-EAR        & 26\% & 22.92 & 1.51 & --   & 0.44 & 1.14 & 1.30 & 27.31 & 1.22 \\
    HVA            & 31\% & 24.84 & 0.89 & --   & 0.16 & 0.69 & --   & 26.57 & 1.11 \\
    SC-0.5         & 16\% & 11.59 & 1.93 & 0.83 & 1.36 & 1.95 & 2.04 & \bestscore{19.70} & 1.01 \\
    SC-0.7         & 23\% & 17.12 & 1.93 & 0.79 & 1.36 & 1.95 & 2.04 & 25.19 & 1.02 \\
    \bottomrule
  \end{tabular}%
  }
  \endgroup
\end{table}

\noindent\textbf{Per-step cost of the attention path.}
Per call and head, exact attention costs $O(\eta n^2D)$ at density $\eta$, compensation up to $O(n^2D/B_k)$, error scoring $O(n^2D/B_q)$, $k$-means $O(n(C_q+C_k)D)$, seriation sorting $O(n\log n)$ and MST construction $O((C_q^2+C_k^2)D)$ every $T_{\mathrm{ref}}$ steps.
\Cref{tab:overhead} breaks a sparse step into the sparse kernel and surrounding stages, averaged over the 40 sparse steps of the first test prompt (with Dens.\ denoting the profiled-prompt density).
Dense self-attention over the same layers takes $64.08$\,s per step on Wan2.2 and $72.23$\,s on HunyuanVideo, and SpargeAttn's Total includes $0.27$\,s and $0.20$\,s of V quantisation.
\method's kernel time scales almost linearly with density: normalised by dense attention time and profiled-prompt density, its ratio is $1.01$--$1.02$, against $1.11$ for HVA, $1.22$--$1.25$ for SVG2 and SVG-EAR, and $1.37$--$1.39$ for Jenga (or $1.01$--$1.02$, $1.10$--$1.15$ and $1.20$--$1.28$ using 50-prompt test densities).
This gap reflects variable-block padding to $128\times96$ CTA tiles, matching the saved-input tile-padding inflation of $1.22$--$1.23\times$ for SVG2/SVG-EAR and $1.11$--$1.12\times$ for HVA \vs $1.00\times$ for \method.
Only SpargeAttn is cheaper per unit density ($0.52$--$0.54$), owing to its INT8/FP8 kernel, which makes it the fastest method overall despite the lowest fidelity.

Conversely, \method incurs the largest overhead: $8.1$\,s per sparse step on HunyuanVideo and $9.8$--$12.5$\,s on Wan2.2 ($32$--$44\%$ of its attention path), compared with $16$--$19\%$ for SVG-EAR and $5$--$7\%$ for HVA.
Its clustering costs $17$--$28\%$ more than SVG2's, and most of the remaining excess comes from curve construction, permutation with seriation sorting ($1.4$--$1.75$\,s on Wan2.2 \vs $0.24$\,s for SVG2), and routing and compensation, which compute page statistics separately ($4.0$--$4.8$\,s combined).
Because this overhead varies little with density ($8.11$ \vs $8.07$\,s at $\tau = 0.5$ and $0.7$), lowering $\tau$ primarily shrinks the exact kernel: moving from $\tau = 0.7$ to $0.5$ cuts kernel time by $32\%$ but raises mean speedup by only $9\%$ ($1.69\times$ to $1.84\times$).
On Wan2.2, CFG-coherent routing saves $2.7$\,s of overhead per step by clustering once per call, more than offsetting the union mask's $5\%$ higher kernel time.

\noindent\textbf{Hardware.}
On the H20, attention and linear layers achieve nearly identical throughput per FLOP: of the dense time spent in attention and linear layers, attention takes $72.4\%$ on Wan2.2 and $86.5\%$ on HunyuanVideo, closely tracking its FLOP share ($72.1\%$ and $86.6\%$).
By contrast, SVG-EAR~\cite{zhou2026svg} reports that attention takes $88.2\%$ of a dense Wan2.2 text-to-video run on an H100 (versus our $67.8\%$), yielding speedups of $1.57\times$ for SVG2 and $1.59\times$ for SVG-EAR under the same 10-step warm-up (versus our $1.34\times$ and $1.32\times$).
This difference follows directly from the hardware balance: when attention accounts for a smaller share of dense runtime, accelerating it yields a smaller end-to-end speedup.
Absolute speedups therefore do not transfer across GPUs, whereas all comparisons in this paper use the same H20 hardware.

\section{Discussion}
\label{sec:discussion}

\noindent\textbf{Relation to prior work.}
\label{sec:method_relation}
Sorting tokens so that similar ones become adjacent and slicing the ordered sequence into fixed blocks predates video generation: Reformer~\cite{kitaev2020reformer} sorts by locality-sensitive hashing (LSH) buckets, SMYRF~\cite{daras2020smyrf} by asymmetric projections and HyperAttention~\cite{han2024hyperattention} by Gray-coded LSH buckets so blocks straddle bucket boundaries, while Routing Transformer~\cite{roy2021efficient} trains online $k$-means routing and Clustered Attention~\cite{vyas2020fast} and Scatterbrain~\cite{chen2021scatterbrain} combine exact sparse attention with query-centroid or low-rank approximations.
Video-attention methods adopt several distinct mappings between feature groups and execution units.
SVG2 and SVG-EAR execute one variable-size block per cluster pair, ClusterAttention~\cite{nordenram2026clusterattention} and MC-Sparse~\cite{chen2026mc} split groups to tile size, and HVA merges clusters and pads them to tiles.
Jenga and DFSAttn~\cite{hu2026dfsattn} slice fixed blocks from space-filling curves over token coordinates rather than features.
\method instead orders semantic clusters so that fixed block and page sizes are decoupled from cluster sizes, allowing each query block to select its own pages.

\noindent\textbf{Position and content jointly inform the layout.}
Because clustering operates on post-RoPE queries and keys, both the relative rotary transformation and the underlying features shape token distances.
This explains how \method incorporates positional and semantic cues jointly, without implying that every fixed page is spatially contiguous or that positional information is absent from prior feature-clustering methods.
Our ordering ablations quantify the benefit of arranging the resulting clusters; isolating the role of positional encoding itself would require a controlled pre-RoPE versus post-RoPE comparison.

\noindent\textbf{The curve is a layout, not a better grouping.}
\method clusters tokens much like SVG2, and the curve does not improve clustering accuracy.
Rather, it provides a layout in which cluster structure survives fixed-size slicing: ordering the same clusters randomly (emulating SVG2's cluster permutation sliced into fixed blocks) loses $3.84$\,dB, and raster order loses $7.14$\,dB.
In exchange, execution becomes regular: the paged kernel runs near dense efficiency per unit density in our profiles, whereas the compared variable-block implementations require $11$--$25\%$ more time.
Selection granularity also becomes an independent design choice: \method selects 64-token pages for 128-token query blocks, whereas SVG-EAR's 1000 key and 400 query clusters average 119 and 297 tokens on HunyuanVideo.
In a cluster-defined layout, finer granularity requires more and smaller clusters, which increases tile under-utilisation; with fixed pages, smaller pages reduce attention error at moderate extra cost.

\noindent\textbf{Sources of the accuracy gain.}
Much of the gain over SVG2 stems from compensation and error-aware routing, which \method shares with SVG-EAR.
On HunyuanVideo, SVG-EAR adds $2.53$\,dB over SVG2 using the same clusters, and \method adds a further $1.76$\,dB over SVG-EAR at lower reported density.
In the 5-dense-step development bridge, replacing SVG-EAR's variable clusters ($29.66$\,dB) with \method's semantic-curve fixed pages and mean-only compensation preserves and slightly improves fidelity ($29.97$\,dB) at lower density and higher speed.
Adding the key-variance correction accounts for most of the remaining gain ($+1.59\pm0.42$\,dB, reaching $31.56$\,dB and $+1.89\pm0.40$\,dB over SVG-EAR), complemented by the $2m_0$ budget policy with re-tuned $\tau,\rho$ ($+1.80\pm0.37$\,dB over top-$p$ at matched density).

On Wan2.2, per-pass accuracy alone does not determine end-to-end fidelity.
Under independent routing, \method attains lower single-pass error on saved inputs than SVG-EAR and HVA, yet trails SVG-EAR on text-to-video by $0.38 \pm 0.16$\,dB and HVA on image-to-video by $0.80 \pm 0.19$\,dB end to end.
Under classifier-free guidance, inter-pass error correlation also governs the guided residual, which per-pass norms overlook.
HVA shares its clustering and attention map across passes, correlating pass errors and explaining its strength on image-to-video where guidance scale is largest.
CFG-coherent routing coordinates \method's two passes and converts both deficits into leads ($+0.48$ and $+1.49$\,dB), underscoring the importance of designing and evaluating sparse attention on the guided output rather than per pass.

\noindent\textbf{Speed from the kernel, cost from the overhead.}
Fixed pages give \method the fastest sparse kernel per unit density among clustering-based methods, alongside the largest auxiliary overhead.
At $\tau = 0.7$, the two roughly balance: \method runs at least as fast as every clustering-based baseline at lower reported density, while its overhead absorbs most of the kernel savings.
Because this overhead remains nearly constant across densities, fusing the auxiliary stages is the primary lever for further acceleration.

\end{document}